\RequirePackage{fix-cm}
\documentclass[10pt,twocolumn,letterpaper]{article}
\usepackage[letterpaper,textwidth=6.90in,top=0.85in,bottom=0.95in,columnsep=0.31in]{geometry}
\usepackage{times,graphicx,amsmath,amssymb,booktabs}
\usepackage[dvipsnames]{xcolor}
\usepackage{tikz}
\usetikzlibrary{arrows.meta}
\usepackage{enumitem}
\setlist[itemize]{leftmargin=*,itemsep=1pt,parsep=0pt,topsep=3pt}
\usepackage{titlesec}
\titleformat{\section}{\large\bfseries}{\thesection}{.62em}{}
\titleformat{\subsection}{\normalsize\bfseries}{\thesubsection}{.62em}{}
\titlespacing*{\section}{0pt}{11pt plus 2pt minus 2pt}{6pt}
\titlespacing*{\subsection}{0pt}{9pt plus 2pt minus 1pt}{4pt}
\usepackage[font=small,labelfont=bf,labelsep=period]{caption}
\usepackage[numbers,sort&compress]{natbib}
\usepackage{xurl}
\usepackage{microtype}
\definecolor{linkblue}{HTML}{245C83}
\usepackage[breaklinks,colorlinks,allcolors=linkblue]{hyperref}
\hypersetup{
  pdftitle={Spatially Generalizable 3D Human Pose Estimation Using Distributed Streamlined mmWave Radars},
  pdfauthor={Qian Li, Lihao Wang, Bo Liang, Haobo Wang, Yixin Yang, Chenren Xu, Renjie Zhao}
}
\renewenvironment{abstract}{\section*{Abstract}\fontsize{10.5}{13}\selectfont\noindent\ignorespaces}{\par}

\title{Spatially Generalizable 3D Human Pose Estimation\\Using Distributed Streamlined mmWave Radars}
\author{Qian Li$^{1,2}$\enspace\enspace Lihao Wang$^{2}$\enspace\enspace Bo Liang$^{1}$\enspace\enspace Haobo Wang$^{1}$\enspace\enspace Yixin Yang$^{1}$\enspace\enspace Chenren Xu$^{1}$\enspace\enspace Renjie Zhao$^{2,*}$}
\date{}
\makeatletter
\renewcommand{\maketitle}{%
  \begingroup\centering
  {\fontsize{17.5}{20.5}\selectfont\bfseries\@title\par}
  \vspace{12pt}
  {\fontsize{10.5}{13}\selectfont\@author\par}
  \vspace{4pt}
  {\normalsize
    $^{1}$Peking University, Beijing, China\qquad
    $^{2}$Johns Hopkins University, Baltimore, MD, USA\par}
  \vspace{3pt}
  {\fontsize{8}{9.5}\selectfont
    qianli.2193@gmail.com,
    lwang231@jhu.edu,
    rambo@pku.edu.cn,
    haobowang25@stu.pku.edu.cn\\
    939251727@qq.com,
    chenren@pku.edu.cn,
    rzhao36@jh.edu
    \quad $^{*}$Corresponding author.\par}
  \endgroup
  \vspace{5pt}%
}
\makeatother

\begin{document}
\setlength{\parskip}{0pt plus 0.3pt}
\raggedbottom
\twocolumn[{%
  \maketitle
  \begingroup

\def\TeaserFrameOne{016}%
\def\TeaserFrameTwo{061}%
\def\TeaserSetupOne{Position}%
\def\TeaserSetupTwo{Orientation}%
\def\TeaserTaskOne{set}%
\def\TeaserTaskTwo{set}%
\def\TeaserTitleLeft{Same-frame pose comparison}%
\def\TeaserTitleRight{Multi-radar dataset}%
\def\TeaserColRGB{RGB}%
\def\TeaserColOurs{Ours (6\texttimes 1T3R)}%
\def\TeaserColTI{TI 3T4R}%
\def\TeaserColAgg{Aggregated}%
\def\TeaserMetricLabel{Abs. MPJPE (mm)}%

\def\TeaserErrorsOne{\TeaserErrors{67.4}{679.4}{365.6}}%
\def\TeaserErrorsTwo{\TeaserErrors{107.7}{259.1}{264.9}}%

\def\TeaserAssetDir{fig/teaser-assets}%
\def\TeaserBodyWidth{45.10bp}%
\def\TeaserFrameCount{619K aligned frames}%
\def\TeaserSensors{7 radars (6\texttimes 1T3R + 1\texttimes 3T4R)}%
\def\TeaserMovements{14 movements}%

\def\TeaserCaption{\textbf{Several inexpensive radars instead of one high-end radar.}
  $n$T$m$R: $n$ transmit and $m$ receive antennas.
  Colors in Ours distinguish six radars. TI and Aggregated use Wave2Body
  (Position set) and mmDiff (Orientation set). Errors are absolute MPJPE over 22 joints.
  On the left, Layout~1 shows the acquisition system and the participant
  positions and orientations used in all four layouts.}%

\def\TeaserTextFont#1{\fontfamily{ptm}\fontsize{#1bp}{#1bp}\selectfont}%

\definecolor{tzLeft}{HTML}{3F6E9E}%
\definecolor{tzDataset}{HTML}{427E75}%
\definecolor{tzInk}{HTML}{222222}%
\definecolor{tzMuted}{HTML}{485C6D}%
\definecolor{tzRule}{HTML}{CCD8DD}%
\definecolor{tzGT}{HTML}{192F4A}%
\definecolor{tzPred}{HTML}{D44123}%
\definecolor{tzRadarInk}{HTML}{233846}%
\definecolor{tzCompact}{HTML}{AC591E}%
\definecolor{tzFront}{HTML}{714D70}%
\definecolor{tzCamera}{HTML}{116C66}%
\definecolor{tzPale}{HTML}{EDF3F8}%
\definecolor{tzHeading}{HTML}{245E97}%

\def\TeaserRGBx{64}%
\def\TeaserOursx{110}%
\def\TeaserTIx{156}%
\def\TeaserAggx{202}%

\def\TeaserRowHeader#1#2#3{%
  \node[tz row,text=tzLeft,font=\TeaserTextFont{6.6}\bfseries]
    at (3.2,-5) {#1};
  \node[tz row] at (3.2,3) {#2};
  \node[tz row] at (3.2,10.5) {OOD};%
}

\def\TeaserPictures#1{%
  \foreach \cx/\prefix/\extension in
    {\TeaserRGBx/rgb/jpg,
     \TeaserOursx/distributed/png,
     \TeaserTIx/ti/png,
     \TeaserAggx/aggregated/png}{%
      \node at (\cx,0) {%
        \includegraphics[width=\TeaserBodyWidth]
        {\TeaserAssetDir/\prefix\string_#1.\extension}};%
  }%
}

\def\TeaserErrors#1#2#3{%
  \node[tz metric,text=tzMuted] at (\TeaserRGBx,0)
    {\TeaserMetricLabel};
  \node[tz value] at (\TeaserOursx,0) {#1};
  \node[tz value] at (\TeaserTIx,0) {#2};
  \node[tz value] at (\TeaserAggx,0) {#3};%
}

\def\TeaserRow#1#2#3#4#5{%
  \begin{scope}[shift={(0,#1)}]
    \TeaserRowHeader{#2}{#3}{#4}
    \TeaserPictures{#4}
    \begin{scope}[shift={(0,27.5)}]
      #5
    \end{scope}
  \end{scope}%
}

\def\TeaserPoseLegend{%
  \begin{scope}[shift={(139,6.9)}]
    \draw[tzGT,line width=.8bp] (0,0)--(8,0);
    \draw[tzGT,fill=white,line width=.58bp]
      (4,0) circle[radius=1bp];
    \node[tz key] at (10,1.9) {Ground truth};

    \draw[tzPred,line width=.85bp,
      dash pattern=on 1.7bp off 1bp] (46,0)--(54,0);
    \fill[tzPred] (50,0) circle[radius=1bp];
    \node[tz key] at (56,1.9) {Prediction};
  \end{scope}%
}

\def\TeaserMovementStrip{%
  \foreach \img [count=\i from 0] in
    {01,02,03,04,05,06,07,08,09,10,11,12,13,14}{%
    \node[anchor=north] at ({245.5+18.5*\i},24.5)
      {\includegraphics[
        width=17.5bp,
        height=23.55bp,
        keepaspectratio]
        {\TeaserAssetDir/movements/movement-\img.jpg}};
  }%
}

\ifdefined\RadarTeaserLayoutsBox\else
  \newsavebox{\RadarTeaserLayoutsBox}
\fi

\sbox{\RadarTeaserLayoutsBox}{%
  \def\sfdefault{phv}%
  \begingroup
\def\LayoutStationRadius{0.8}%
\def\LayoutAimCenter{\ang+180}%
\def\LayoutAimXY#1#2{atan2((#2)-\rad*sin(\ang),(#1)-\rad*cos(\ang))}%
\def\LayoutAimPair#1#2{\LayoutAimXY
  {\LayoutStationRadius*(cos(#1)+cos(#2))/2}
  {\LayoutStationRadius*(sin(#1)+sin(#2))/2}}%
\def\LayoutAimHalf#1{\LayoutAimXY
  {0.5*\LayoutStationRadius*cos(#1)}{0.5*\LayoutStationRadius*sin(#1)}}%

\def\LOneRadars{%
  1/85.000/1.850/\LayoutAimCenter/south west,%
  2/145.607/1.895/\LayoutAimCenter/south east,%
  3/216.307/1.868/\LayoutAimCenter/north east,%
  4/264.445/1.747/\LayoutAimCenter/north east,%
  5/337.850/1.689/\LayoutAimCenter/north west,%
  6/15.316/1.912/\LayoutAimCenter/south west}%
\def\LTwoRadars{%
  1/135/2.00/\LayoutAimPair{90}{150}/south east,%
  2/180/1.55/\LayoutAimCenter/east,%
  3/225/2.00/\LayoutAimPair{210}{270}/north east,%
  4/315/2.00/\LayoutAimPair{270}{330}/north west,%
  5/0/1.55/\LayoutAimCenter/west,%
  6/45/2.00/\LayoutAimPair{30}{90}/south west}%
\def\LThreeRadars{%
  1/120/2.00/\LayoutAimCenter/south east,%
  2/200/1.80/\LayoutAimHalf{90}/east,%
  3/240/2.00/\LayoutAimCenter/north east,%
  4/300/2.00/\LayoutAimCenter/north west,%
  5/30/2.00/\LayoutAimHalf{270}/west,%
  6/60/2.00/\LayoutAimCenter/south west}%
\def\LFourRadars{%
  1/105/1.75/270/south east,%
  2/255/1.75/90/north east,%
  3/285/1.80/\LayoutAimCenter/north west,%
  4/325/1.80/\LayoutAimCenter/north west,%
  5/10/1.80/\LayoutAimCenter/west,%
  6/70/1.80/\LayoutAimHalf{30}/south west}%
\definecolor{msInk}{HTML}{263A47}%
\definecolor{msSoft}{HTML}{637784}%
\definecolor{msLight}{HTML}{CBD6DB}%
\definecolor{msCompact}{HTML}{AC591E}%
\definecolor{msFront}{HTML}{714D70}%
\definecolor{msCamera}{HTML}{116C66}%
\definecolor{msHead}{HTML}{245E97}%
\definecolor{msRing}{HTML}{89A8C4}%
\definecolor{msPale}{HTML}{EFF4F8}%
\definecolor{layBlue}{HTML}{345F9B}%
\definecolor{layGreen}{HTML}{387348}%
\definecolor{layRed}{HTML}{A7454B}%
\def\msUnit{10.5}%
\tikzset{
  ms id/.style={font=\sffamily\bfseries\fontsize{5.20bp}{5.6bp}\selectfont},
  ms title/.style={anchor=base,font=\sffamily\bfseries\fontsize{7.15bp}{7.5bp}\selectfont},
  ms dim text/.style={font=\sffamily\fontsize{4.95bp}{5.3bp}\selectfont,text=msSoft},
  pics/ms compact/.style={code={
    \begin{scope}[x=1bp,y=1bp]
      \draw[panelcolor,line width=.48bp] (1.4,0)--(4.55,0);
      \fill[panelcolor] (1.72,0)--(-.92,1.02)--(-.92,-1.02)--cycle;
    \end{scope}}},
  pics/ms front/.style={code={
    \begin{scope}[x=1bp,y=1bp]
      \draw[msFront,line width=.43bp] (1.4,0)--(3.45,0);
      \fill[msFront] (1.7,0)--(-1,1.09)--(-1,-1.09)--cycle;
      \draw[white,line width=.30bp] (-.52,-.63)--(-.52,.63);
    \end{scope}}},
  pics/ms rgb/.style={code={
    \begin{scope}[x=1bp,y=1bp]
      \draw[draw=msCamera,fill=msCamera!10,line width=.49bp]
          (-1.65,-1.18) rectangle (.59,1.18);
      \fill[msCamera] (.59,-.57)--(1,-.57)--(1.93,-.91)--
                      (1.93,.91)--(1,.57)--(.59,.57)--cycle;
    \end{scope}}},
  pics/ms depth/.style={code={
    \begin{scope}[x=1bp,y=1bp]
      \path[fill=msCamera,rounded corners=.50bp] (-2.15,-.86) rectangle (2.15,.86);
      \foreach \x in {-1.32,1.32}{\fill[white] (\x,0) circle[radius=.29bp];}
    \end{scope}}},
  pics/ms pc/.style={code={
    \begin{scope}[x=1bp,y=1bp]
      \draw[draw=msInk,fill=msPale,line width=.49bp,rounded corners=.24bp]
          (-1.9,-.83) rectangle (1.9,1.28);
      \draw[msInk,line width=.49bp] (0,-.84)--(0,-1.61) (-.99,-1.61)--(.99,-1.61);
    \end{scope}}}%
}%
\def\msStations#1{%
  \fill[msPale] (0,0) circle[radius=\LayoutStationRadius];
  \draw[msRing,line width=.32bp,dash pattern=on 1.05bp off .84bp]
      (0,0) circle[radius=\LayoutStationRadius];
  \foreach \heading in {90,150,210,270,330,30}{%
    \ifnum#1=1\relax
      \begin{scope}[rotate=\heading]
        \foreach \start/\tip in {0/.456,\LayoutStationRadius/1.15}{%
          \draw[msHead,line width=.45bp] (\start,0)--(\tip,0);
          \fill[msHead] (\tip,0)--({\tip-.165},.075)--({\tip-.165},-.075)--cycle;}
      \end{scope}
    \fi
    \fill[msHead] (\heading:\LayoutStationRadius) circle[radius=.54bp];}
  \fill[msHead] (0,0) circle[radius=.61bp];}%
\def\msMiniPanel#1#2#3#4{%
  \begin{scope}[shift={(#1,51.5)}]
    \colorlet{panelcolor}{#3}%
    \node[ms title,text=panelcolor] at (0,24.1) {Layout #2};
    \begin{scope}[x=\msUnit bp,y=\msUnit bp]
      \msStations{0}
      \node[font=\sffamily\fontsize{4.15bp}{4.4bp}\selectfont,
            text=msSoft,anchor=south west] at (.08,.045) {O};
      \foreach \rid/\ang/\rad/\bore/\labelanchor in #4 {%
        \pgfmathsetmacro{\boreangle}{\bore}%
        \pic[rotate=\boreangle] at (\ang:\rad) {ms compact};%
        \csname msMiniLabel#2\endcsname
        \node[ms id,anchor=\msAnchor,text=panelcolor] at
          ({\rad*cos(\ang)+\msDX},{\rad*sin(\ang)+\msDY}) {R\rid};}
    \end{scope}
  \end{scope}}%
\def\msLabel#1#2#3{\def\msAnchor{#1}\def\msDX{#2}\def\msDY{#3}}%
\expandafter\def\csname msMiniLabel2\endcsname{%
  \ifcase\rid\or\msLabel{south east}{-.05}{.13}%
  \or\msLabel{east}{-.16}{0}\or\msLabel{north east}{-.05}{-.13}%
  \or\msLabel{north west}{.05}{-.13}\or\msLabel{west}{.16}{0}%
  \or\msLabel{south west}{.05}{.13}\fi}%
\expandafter\def\csname msMiniLabel3\endcsname{%
  \ifcase\rid\or\msLabel{east}{-.15}{.095}%
  \or\msLabel{south east}{-.02}{.13}\or\msLabel{east}{-.14}{-.07}%
  \or\msLabel{west}{.14}{-.07}\or\msLabel{north west}{.015}{-.15}%
  \or\msLabel{west}{.14}{.09}\fi}%
\expandafter\def\csname msMiniLabel4\endcsname{%
  \ifcase\rid\or\msLabel{east}{-.15}{.05}%
  \or\msLabel{east}{-.15}{-.04}\or\msLabel{north west}{.05}{-.105}%
  \or\msLabel{west}{.12}{-.04}\or\msLabel{south}{.02}{.14}%
  \or\msLabel{west}{.16}{.09}\fi}%
\begin{tikzpicture}[x=1bp,y=1bp,line cap=round,line join=round,
    every node/.style={inner sep=0pt,outer sep=0pt}]
  \path[use as bounding box] (0,0) rectangle (258,82);
  \begin{scope}[shift={(53.4,37.5)}]
  \colorlet{panelcolor}{msCompact}
  \node[ms title,text=msCompact] at (0,38.1) {Layout 1\enspace\textperiodcentered\enspace Sensor setup};
  \begin{scope}[x=\msUnit bp,y=\msUnit bp]
    \foreach \sign in {-1,1}{
      \draw[msLight,line width=.30bp] (-3.62,{2.9*\sign})--(-3.35,{2.9*\sign});
      \draw[msLight,line width=.30bp] ({3.15*\sign},-3.45)--({3.15*\sign},-3.12);}
    \draw[msSoft,line width=.30bp] (-3.55,-2.9)--(-3.55,2.9);
    \draw[msSoft,line width=.30bp] (-3.15,-3.37)--(3.15,-3.37);
    \foreach \sign in {-1,1}{
      \fill[msSoft] (-3.55,{2.9*\sign})--(-3.60,{2.74*\sign})--(-3.50,{2.74*\sign})--cycle;
      \fill[msSoft] ({3.15*\sign},-3.37)--({2.99*\sign},-3.42)--({2.99*\sign},-3.32)--cycle;}
    \node[ms dim text,rotate=90,fill=white,inner sep=.75bp] at (-3.55,0) {5.8 m};
    \node[ms dim text,fill=white,inner xsep=.9bp] at (0,-3.37) {6.3 m};
    \foreach \cid/\sx/\sy/\anchor in {1/-1/1/west,2/-1/-1/west,3/1/-1/east,4/1/1/east}{
      \pgfmathsetmacro{\aim}{atan2(-\sy*2.9,-\sx*3.15)}
      \pic[rotate=\aim] at ({3.15*\sx},{2.9*\sy}) {ms rgb};
      \node[ms id,anchor=\anchor,text=msCamera] at ({2.89*\sx},{2.9*\sy}) {C\cid};}
    \pic at (-.79,2.9) {ms pc};
    \node[ms id,anchor=west,text=msInk] at (-.50,2.9) {PC};
    \msStations{1}
    \foreach \rid/\ang/\rad/\bore/\labelanchor in \LOneRadars{
      \pgfmathsetmacro{\boreangle}{\bore}
      \pic[rotate=\boreangle] at (\ang:\rad) {ms compact};
      \ifnum\rid=1\relax
        \node[ms id,anchor=south,text=msCompact] at (.27,2.02) {R1};
      \else
        \node[ms id,anchor=\labelanchor,text=msCompact]
           at (\ang:{\rad+.16}) {R\rid};
      \fi}
    \pic[rotate=-90] at (98:1.8) {ms front};
    \node[ms id,anchor=east,text=msFront] at (-.43,1.62) {R0};
    \draw[msCamera,line width=.41bp] (82:1.8)--(.91,1.68);
    \fill[msCamera] (82:1.8) circle[radius=.39bp];
    \pic at (1.105,1.68) {ms depth};
    \node[ms id,anchor=west,text=msCamera] at (1.395,1.68) {C0};
  \end{scope}
\end{scope}%
  \msMiniPanel{132.7}{2}{layBlue}{\LTwoRadars}%
  \msMiniPanel{183.0}{3}{layGreen}{\LThreeRadars}%
  \msMiniPanel{232.65}{4}{layRed}{\LFourRadars}%
\end{tikzpicture}%
\endgroup%
\unskip
}

\def\TeaserLayoutLegend{%
  \begin{scope}[shift={(345.4,112.2)},line cap=round,line join=round]

    \tikzset{
      tz device/.style={
        anchor=base west,
        font=\TeaserTextFont{5.55},
        text=tzInk
      }
    }

    \draw[tzRule,line width=.35bp] (0,-4.2)--(148.6,-4.2);

    \fill[tzCompact]
      (0,-1.45)--(3.4,0)--(0,1.45)--cycle;
    \draw[tzCompact,line width=.51bp] (3.2,0)--(5.1,0);
    \node[tz device] at (6.8,1.8)
      {R1--R6\enspace 1T3R radars};

    \fill[tzFront]
      (0,7.25)--(4.15,8.7)--(0,10.15)--cycle;
    \draw[white,line width=.46bp]
      (.63,7.8)--(.63,9.6);
    \node[tz device] at (6.8,10.5)
      {R0\enspace 3T4R radar};

    \draw[tzRadarInk,fill=tzPale,
      line width=.43bp,rounded corners=.2bp]
      (0,15.9) rectangle (4.35,18.5);
    \draw[tzRadarInk,line width=.43bp]
      (2.17,18.5)--(2.17,19.4)
      (1,19.4)--(3.35,19.4);
    \node[tz device] at (6.8,19.2)
      {Control PC};

    \begin{scope}[shift={(76,0)}]

      \path[fill=tzCamera,rounded corners=.7bp]
        (-.1,-.95) rectangle (4.6,.95);
      \foreach \xx in {.65,3.8} {
        \fill[white] (\xx,0) circle[radius=.33bp];
      }
      \node[tz device] at (6.9,1.8)
        {C0\enspace RGB-D camera};

      \draw[tzCamera,fill=tzCamera!12,line width=.46bp]
        (0,7.45) rectangle (2.85,9.95);
      \fill[tzCamera]
        (2.85,8.05)--(4.65,7.45)--(4.65,9.95)--(2.85,9.35)--cycle;
      \node[tz device] at (6.9,10.5)
        {C1--C4\enspace RGB cameras};

      \draw[tzHeading,line width=.55bp]
        (-.45,17.4)--(4.55,17.4);
      \fill[tzHeading]
        (2.5,16.4)--(4.85,17.4)--(2.5,18.4)--cycle;
      \node[tz device] at (6.9,19.2)
        {Participant orientation};

    \end{scope}
  \end{scope}%
}

\def\TeaserArtwork{%
  \begin{tikzpicture}[
    x=1bp,
    y=-1bp,
    every node/.style={
      inner sep=0pt,
      outer sep=0pt,
      text=tzInk
    },
    tz heading/.style={
      anchor=base west,
      font=\TeaserTextFont{8.5}\bfseries
    },
    tz col/.style={
      anchor=base,
      font=\TeaserTextFont{6.55}\bfseries
    },
    tz row/.style={
      anchor=base west,
      font=\TeaserTextFont{5.8}
    },
    tz metric/.style={
      anchor=base,
      font=\TeaserTextFont{5.35}
    },
    tz value/.style={
      anchor=base,
      font=\TeaserTextFont{6.25}
    },
    tz key/.style={
      anchor=base west,
      font=\TeaserTextFont{5.65},
      text=tzMuted
    },
    tz detail/.style={
      anchor=base west,
      font=\TeaserTextFont{6.25},
      text=tzInk
    }
  ]

    \path[use as bounding box]
      (0,0) rectangle (495.01417,136.9);

    \begin{scope}[overlay]

      \begin{scope}[xshift=-234bp]

        \node[tz heading,text=tzDataset]
          at (236.8,9) {\TeaserTitleRight};

        \draw[tzRule,line width=.45bp]
          (236.8,12.8)--(494.5,12.8);

        \node[tz detail]
          at (236.8,20.8) {
            \TeaserFrameCount\enspace\textperiodcentered\enspace
            \TeaserSensors
          };

        \node[
          anchor=base east,
          font=\TeaserTextFont{6.25}\bfseries,
          text=tzDataset
        ] at (494.5,20.8) {\TeaserMovements};

        \TeaserMovementStrip

        \draw[tzRule,line width=.35bp]
          (236.8,51.3)--(494.5,51.3);

        \node[anchor=north west] at (236.8,53.1)
          {\usebox{\RadarTeaserLayoutsBox}};

        \TeaserLayoutLegend

      \end{scope}

      \draw[tzRule,line width=.45bp]
        (265.5,1.9)--(265.5,134.6);

      \begin{scope}[xshift=267bp]

        \node[tz heading,text=tzLeft]
          at (2.9,9) {\TeaserTitleLeft};

        \TeaserPoseLegend

        \draw[tzRule,line width=.45bp]
          (2.9,12.8)--(224.6,12.8);

        \node[tz col] at (\TeaserRGBx,20.8)
          {\TeaserColRGB};

        \node[tz col] at (\TeaserOursx,20.8)
          {\TeaserColOurs};

        \node[tz col] at (\TeaserTIx,20.8)
          {\TeaserColTI};

        \node[tz col] at (\TeaserAggx,20.8)
          {\TeaserColAgg};

        \TeaserRow
          {47.3}
          {\TeaserSetupOne}
          {\TeaserTaskOne}
          {\TeaserFrameOne}
          {\TeaserErrorsOne}

        \draw[tzRule,line width=.35bp]
          (2.9,78.9)--(224.6,78.9);

        \TeaserRow
          {104.45}
          {\TeaserSetupTwo}
          {\TeaserTaskTwo}
          {\TeaserFrameTwo}
          {\TeaserErrorsTwo}

      \end{scope}

    \end{scope}

  \end{tikzpicture}%
}

\begingroup
  \centering
  \captionsetup{type=figure,skip=4pt}
  \resizebox{\textwidth}{!}{\TeaserArtwork}\par
  \captionof{figure}{\TeaserCaption}
  \label{fig:teaser}\label{fig:setup}
\endgroup
\endgroup

  \vspace*{10pt}
}]

\begin{abstract}
Millimeter-wave (mmWave) radar offers privacy advantages and robustness to lighting variations for 3D human pose estimation. However, limited spatial generalization and the cost of high-resolution radar hardware hinder its widespread application. To address these challenges, we introduce \textbf{mmSpaceRig}, a synchronized capture system comprising six low-cost 1T3R radars, one 3T4R radar, and five cameras. Using this system, we construct \textbf{mmSpace}, a benchmark containing 619K temporally aligned frames across six human positions, six orientations, and four radar layouts. We further propose \mbox{\textbf{mmGeoFuse}}, a geometry-aware multi-view framework for 3D human pose estimation from 1T3R radar point clouds. Specifically, \mbox{mmGeoFuse} estimates pelvis locations and body poses in each radar's local coordinate system, aligns per-view predictions using known sensor geometry, and refines bone orientations using complementary views and temporal information. Compared with the best-performing 3T4R radar baseline, our six-1T3R configuration reduces absolute MPJPE by 87.6\% on unseen positions and 47.7\% on unseen orientations. Ablation studies identify explicit geometric fusion as a key contributor to generalization across unseen radar layouts. Moreover, a configuration using only four 1T3R radars matches or outperforms the 3T4R baseline on the evaluated position and orientation tests.
\end{abstract}

\section{Introduction}
\label{sec:introduction}

Advances in 3D human pose estimation have made it possible to measure gait and assess movement during rehabilitation from ordinary video~\cite{uhlrich2023opencap}. In homes and care facilities, however, continuous video recording raises privacy concerns. Millimeter-wave (mmWave) radar offers a privacy-preserving alternative: it works in darkness and measures reflections without recording faces or clothing textures~\cite{chen2022mmbody,su2025high}. %
Radar-based pose estimation could therefore support continuous health monitoring and activity tracking in private spaces.

Despite the advantages mentioned above, there are two main obstacles that limit the practical deployment of mm-wave radar systems. First, radar pose models generalize poorly across space. What a radar observes depends on where the person stands and which way they face, so a model trained at some positions and orientations loses accuracy at others~\cite{xue2023mmgpe,guo2026dghmesh}, and moving the radars changes the observations again. A single viewpoint aggravates the problem, since body parts that face away from the radar return little signal~\cite{li2023mmego}. Second, most existing radar pose systems rely on higher-resolution automotive radars, such as radars with three transmit and four receive antennas (3T4R) or imaging radars~\cite{xue2021mmmesh,yang2023mmfi,chen2022mmbody,liu2026densepose}, whose cost and power consumption hinder everyday use.

To address the current issues of poor generalizability and high cost, we propose a low-cost, low-power multi-view mmWave radar system built from several streamlined radars already shipped in commodity sleep and presence sensors~\cite{google2021nesthub,amazon2022halorise,aqara2023fp2}. Each radar is compact and energy-efficient enough to be embedded in smart-home and IoT devices~\cite{infineon2025cy8ckit,infineon2023bgt60tr13c}. This system holds promise for simultaneously addressing the problem of information loss caused by a limited number of viewpoints, as well as the high-cost and high-power-consumption bottlenecks inherent in current radar systems. Nevertheless, realizing this potential raises two core technical challenges. First, no existing benchmark evaluates the proposed system across human positions, body orientations, and radar layouts. Second, each low-cost radar has limited angular resolution, and yields sparse, noisy, and partial point clouds, which calls for a new multi-view fusion method tailored to these low-resolution radars.

To tackle the two challenges of the system described above, we first construct \textbf{mmSpace}, a multi-radar dataset and benchmark of \textbf{619,128 aligned frames} (18.7\,h) from 12 participants performing 14 movements, recorded by six low-cost radars in four layouts and by a higher-resolution reference radar on the same frames. Unlike existing radar pose datasets (Table~\ref{tab:dataset_comparison}), it prescribes six positions and six orientations over $360^\circ$ and four physical radar layouts, so each kind of spatial shift can be tested separately.

Second, we develop \textbf{mmGeoFuse}, a multi-view radar 3D pose estimation framework based on geometric fusion. To reduce the need to learn layout-specific spatial relationships, mmGeoFuse combines a shared per-view encoder for local feature extraction with an explicit geometric fusion module that aligns pose predictions using known radar extrinsics. To handle localization outliers separately from articulated body estimation, we decouple root and body prediction and robustly fuse the root hypotheses. Finally, to resolve remaining articulation ambiguities after fusion, we introduce a temporal bone-direction refinement module that exploits pose history and complementary views while preserving the fused bone lengths and root position.

The experimental results show that our approach demonstrates excellent spatial generalization. Compared with the best model on the single higher-resolution 3T4R radar, the proposed approach reduces absolute MPJPE by \textbf{87.6\%} and \textbf{47.7\%} at held-out positions and orientations, and keeping the six views separate instead of merging them reduces this error by \textbf{80.4\%} and \textbf{44.1\%}. Even four low-cost radars, at a lower total board cost than one higher-resolution radar, match or surpass it on all tests.

In summary, the main contributions of this work are:
\begin{itemize}
    \item mmSpaceRig, a synchronized multimodal data capture system that records six low-cost 1T3R radars, a higher-resolution  3T4R reference radar, and five cameras on common timestamps for same-frame comparison.
    \item mmSpace, a multi-radar pose benchmark that varies human positions, body orientations, and physical radar layouts, with a held-out test for each.
    \item mmGeoFuse, a multi-view fusion framework, which predicts in each radar's own local frame and globally fuses with known geometry, generalizing to unseen positions, orientations, and layouts.
\end{itemize}

\section{Related Work}
\label{sec:related_work}

\noindent\textbf{Single-view radar pose estimation.}
Building on RF-based human sensing~\cite{adib2015rfcapture,zhao2018rfpose,zhao2018rfpose3d,jiang2020wipose,yan2024personinwifi3d}, single-view methods infer joint information from sparse point clouds, heatmaps, or radar tensors~\cite{sengupta2020mmpose,an2021mars,shi2022mpose,kato2025raptr,wang2026rfhoi}: mmMesh~\cite{xue2021mmmesh} regresses parametric human meshes from point clouds, mmDiff~\cite{fan2024mmdiff} guides pose diffusion with local reflections and kinematic priors, and Wave2Body~\cite{liang2026wave2body} maps radar features into discrete body tokens. However, when subjects move off-axis or face away from the radar, limb surfaces deflect energy away from the receiver, leaving sparse returns where a single point cloud can correspond to multiple poses. Moreover, existing single-view studies mostly rely on costly, power-hungry 3T4R radars~\cite{an2022mri,yang2023mmfi,cui2023milipoint,engel2025mmradpose,su2025high} or even higher-end arrays~\cite{ho2024rtpose,fan2026m4human,chen2022mmbody,wu2023rfmask,guo2026dghmesh}. We instead ask: \emph{using only 1T3R per radar without increasing hardware cost, to what extent can trading per-radar channels for additional viewpoints compensate for information missing from a single view?}

\noindent\textbf{Multi-radar sensing and fusion.}
The gain from adding radars depends heavily on sensor placement~\cite{lee2023hupr,kini2024transhupr,xie2024rpm2,zhang2024super,kato2026rhamp}. Co-located designs include HuPR~\cite{lee2023hupr}, which spaces two boards 3\,cm apart with a $90^\circ$ rotation for complementary angular resolution; milliMamba~\cite{kini2026millimamba}, which leverages adjacent joints and frames to recover joints lost to specular reflection; and MMVR~\cite{rahman2024mmvr}, which pairs orthogonal radars to record multi-view indoor heatmaps. Distributed radars further enable activity or gait recognition~\cite{li2021sequential,guendel2021continuous,hor2023mvdoppler,zuo2025rfbehavior}, tracking~\cite{canil2024oracle}, and coherent aperture synthesis~\cite{ti_cascade_imaging,wang2020displaced,li2025medusa,sun2026muldar}. For 3D pose, MVDoppler-Pose~\cite{choi2025mvdopplerpose} places radars across a walking zone so a second view resolves motion tangential to the first. For most current multi-view radar-based human pose estimation systems, the high cost of hardware remains one of the obstacles that hinders their ubiquitous deployment.
Meanwhile, Argus~\cite{duan2025argus} mounts two 1T3R radars on the head for mesh reconstruction (matching higher-channel head-mounted radar~\cite{li2023mmego}), and platforms like OctoNet~\cite{yuan2025octonet} support distributed capture. Yet unlike multi-camera geometry~\cite{iskakov2019learnable,qiu2019crossview,tu2020voxelpose}, altering relative radar geometry shifts reflection signatures, and layout generalization remains underexplored. We deploy 6 synchronized 1T3R radars around a room under varying human positions, orientations, and physical radar layouts. Varying $K = 1\text{--}6$ views on the exact same recordings to compare point-cloud, feature, and pose fusion answers a key question: \emph{for the same action, how many views and which fusion stage are needed to improve pose estimation?}

\noindent\textbf{Spatial generalization benchmarks.}
Spatial coverage and train/test splits target distinct evaluation goals. MiliPoint~\cite{cui2023milipoint} records frontal motion within $1\,\text{m} \times 1\,\text{m}$, while M4Human~\cite{fan2026m4human} captures free-space motion split by random clips, subjects, or actions. MM-Fi~\cite{yang2023mmfi} and MMVR~\cite{rahman2024mmvr} evaluate cross-environment transfer (akin to WiFi cross-layout studies~\cite{yan2024personinwifi3d,jia2026perceptalign}), and MVDoppler-Pose~\cite{choi2025mvdopplerpose} reports errors across distances and walking angles for unseen subjects (complementing unseen-distance tests in mPose~\cite{shi2022mpose}). However, mainstream benchmarks~\cite{chen2022mmbody,fan2026m4human,yang2023mmfi,rahman2024mmvr} do not hold out unseen locations or orientations to assess spatial generalization. The few studies with spatial splits~\cite{engel2025mmradpose,guo2026dghmesh,su2025high,xue2023mmgpe} only test three frontal directions ($0^\circ\text{--}180^\circ$) or frontal orientation shifts ($0^\circ\text{--}90^\circ$), omitting back-facing views; DGHMesh~\cite{guo2026dghmesh} holds out one of three positions or orientations but evaluates them on different action subsets. Instead, we record 14 actions across 12 preset location--orientation configurations (6 uniform orientations over $360^\circ$), enabling fair comparisons under identical actions and subjects via 6-fold cross-validation on unseen positions and orientations. Finally, we physically reconfigure the 6 indoor radars into 4 layouts, holding out one unseen layout per fold to test radar-geometry generalization. Table~\ref{tab:dataset_comparison} compares mmSpace with radar pose
datasets whose protocols we could verify.

\begin{table}[t]
\centering
\scriptsize
\setlength{\tabcolsep}{0.7pt}
\renewcommand{\arraystretch}{1.10}
\caption{Radar pose datasets by prescribed positions and orientations (P/O),
physical layouts ($L$), and held-out tests.}
\label{tab:dataset_comparison}
\begin{tabular*}{\columnwidth}{@{\extracolsep{\fill}}llrccccc@{}}
\toprule
 & & & \multicolumn{2}{c}{Acquisition} & \multicolumn{3}{c}{Held-out test} \\
\cmidrule(lr){4-5}\cmidrule(lr){6-8}
Dataset & Radar setup & \shortstack{Frames\\(K)} & P/O & $L$ & Pos. & Ori. & Layout \\
\midrule
mmMesh~\cite{xue2021mmmesh}
 & 1$\times$3T4R & 480 & traj. & -- & -- & -- & -- \\
mmBody~\cite{chen2022mmbody}
 & 1$\times$48T48R & ${>}200$ & n.r. & -- & -- & -- & -- \\
MM-Fi~\cite{yang2023mmfi}
 & 1$\times$3T4R & 321 & n.r. & -- & -- & -- & -- \\
M4Human~\cite{fan2026m4human}
 & 1$\times$20T20R & 661 & free & -- & -- & -- & -- \\
mmRadPose~\cite{engel2025mmradpose}
 & 1$\times$3T4R & 203 & n.r./3 & -- & -- & -- & -- \\
mmFree-Pose~\cite{su2025high}
 & 1$\times$3T4R & 4.5\textsuperscript{a} & n.r./3 & -- & -- & -- & -- \\
MMVR~\cite{rahman2024mmvr}
 & 2$\times$12T16R & 345 & n.r. & n.r. & -- & -- & -- \\
\shortstack[l]{MVDoppler-\\Pose~\cite{choi2025mvdopplerpose}}
 & 2$\times$3T4R & n.r. & traj. & 1 & -- & -- & -- \\
DGHMesh~\cite{guo2026dghmesh}
 & 1$\times$12T16R
 & 360 & 3/3 & 1 & $\checkmark$ & $\checkmark$ & -- \\
OctoNet~\cite{yuan2025octonet}
 & 5$\times$3T4R + 1$\times$20T20R & 3,740\textsuperscript{b} & n.r. & n.r. & -- & -- & -- \\
\midrule
\textbf{mmSpace}
 & \textbf{6$\times$1T3R + 1$\times$3T4R}
 & \textbf{619} & \textbf{6/6} & \textbf{4}
 & $\checkmark$ & $\checkmark$ & $\checkmark$ \\
\bottomrule
\end{tabular*}
\par\vspace{1pt}
\parbox{\columnwidth}{\raggedright\scriptsize
$n$T$m$R: $n$ transmit, $m$ receive antennas; traj.: walking trajectories;
n.r.: not reported. \textsuperscript{a}Aligned samples.
\textsuperscript{b}Frames summed across radars.}
\end{table}

\section{The mmSpace Dataset and Benchmark}
\label{sec:dataset}

To explore whether, and to what degree, multiple low-cost radars can mitigate single-view performance degradation from incomplete observations without increasing system hardware cost, we build a synchronized multi-radar capture system. To enable a fair and comprehensive comparison of spatial generalization across both paradigms, we establish a mmSpace benchmark covering 6 standing locations, 6 orientations uniformly sampling $360^\circ$, and 4 physical layouts of the 6 low-cost radars, as detailed in the following subsections.

\noindent\textbf{Sensing system.}
We developed \textbf{mmSpaceRig}, a multimodal human motion capture system comprising 12 recording devices, as illustrated in Figure~\ref{fig:teaser} (left). The system consists of one TI IWR6843ISK 3T4R radar (R0); six Infineon CY8CKIT-062S2-AI evaluation boards (R1--R6), each equipped with a 1T3R BGT60TR13C radar; an Intel RealSense D435 RGB-D camera (C0); and four RGB cameras (C1--C4). The RealSense camera defines the world coordinate system and provides a reference for the TI radar's extrinsic calibration, while the four RGB cameras are used to obtain pose annotations with EasyMocap~\cite{easymocap,shuai2022multinb}. A single PC coordinates the start and stop of data acquisition across all 12 devices using shared software synchronization signals, with timestamps recorded for subsequent temporal alignment.

\begin{figure}[tb]
  \centering
  \resizebox{\columnwidth}{!}{\input{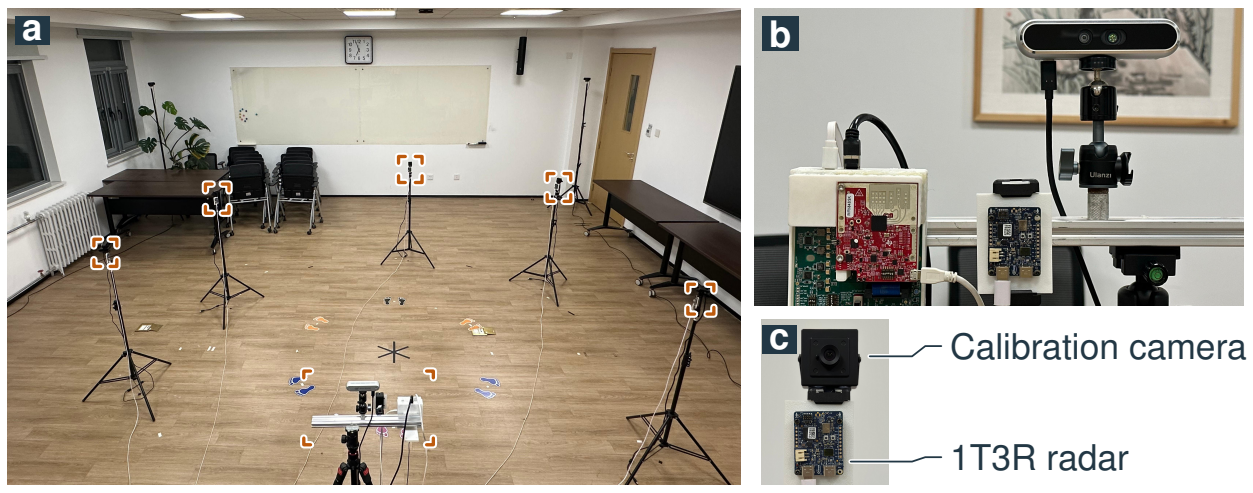}}
  \caption{L1 deployment (a). The front rig (b) carries the TI radar, compact
    radar, and RGB-D camera from left to right. A calibration camera sits
    above a compact radar (c).}
  \label{fig:mmSpace_hardware}
\end{figure}

For extrinsic calibration, each 1T3R radar is paired with an additional camera (Figure~\ref{fig:mmSpace_hardware}c). These six auxiliary cameras are used exclusively for calibration and are not part of the 12 recording devices. Before data collection, we estimate the intrinsics and extrinsics of all recording and calibration cameras using standard planar-target calibration~\cite{zhang2000flexible}. Each 1T3R radar's extrinsics are then derived from its paired camera's extrinsics using a physically measured translation between them. Figure~\ref{fig:mmSpace_hardware}a shows the overall physical setup, while Figure~\ref{fig:mmSpace_hardware}b and c provide close-up views of the hardware.

\noindent\textbf{Data collection.}
To separately evaluate the effects of human position and orientation on system performance, we define two sets within a circle of radius 0.8\,m, as illustrated in Figure~\ref{fig:teaser} (left). In the Position set, participants stand at six evenly spaced positions along the circumference, facing outward. In the Orientation set, participants stand at the center and face six directions at $60^\circ$ intervals, covering the full $360^\circ$. Each set includes one additional frontal-facing round. In one recording, a single participant completes all 14 rounds across both sets, with each round containing 14 predefined actions performed for 15 seconds each, yielding 196 action sessions and approximately 49 minutes of data.

As shown in Figure~\ref{fig:teaser} (left), the 14 movements include heel raises, marching in place, bent-arm shoulder
openings, jogging in place, shadow boxing, torso rotations, chest expansion,
standing side bends, side steps with overhead reaches, bent-arm shoulder
rotations, forward bends, alternating side kicks, arm raises with backward leg
extensions, and squats with arm swings. Each starts and ends in a stationary
standing pose, with continuous repetitions at a self-selected, comfortable pace.

To further examine the effects of radar placement, we consider four radar layouts (L1--L4), as shown in Figure~\ref{fig:teaser} (left). We made 11, 4, 4, and 4 recordings under these layouts, respectively. In total, mmSpace comprises 4,508 action sessions from 23 recordings of 12 participants \mbox{(4 women and 8 men)}\footnote{All participants provided written informed consent covering research use, inter-institutional data transfer, secondary research use, and potential public release of derived data with identifying human features removed.}, totaling 18.7 hours of recordings. After timestamp-based alignment across all recording devices, we obtain 619,128 synchronized frames.

\section{Methodology}
\label{sec:methodology}

\begin{figure*}[t]
    \centering
    \input{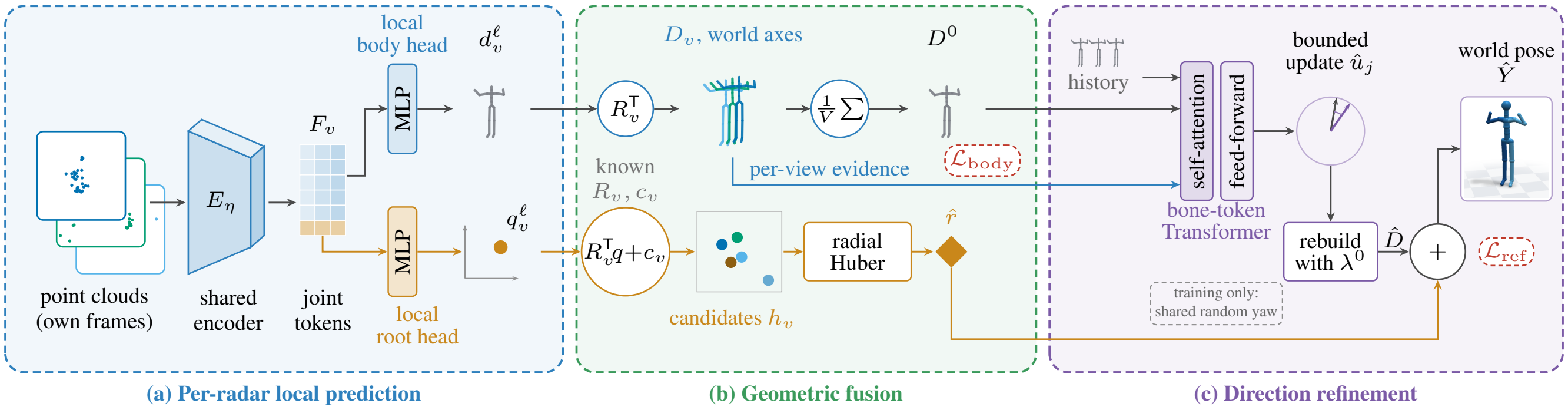}
    \caption{\textbf{mmGeoFuse: sensor-local prediction with explicit geometric
    fusion.} (a)~Each radar's point cloud stays in its own frame; a shared
    encoder and two shared heads predict the local root $q^\ell_v$ and body
    offsets $d^\ell_v$. (b)~The known radar pose $(R_v,c_v)$ maps the roots to
    world candidates $h_v$, which radial Huber fusion combines into $\hat r$, and
    rotates the offsets into world axes, where they are averaged into the coarse
    body $D^0$. (c)~A bone-token Transformer uses $D^0$, its history and the
    per-view bodies $D_v$ to rotate each bone by a bounded amount; the body is
    rebuilt with the coarse bone lengths $\lambda^0$ and added to $\hat r$. A
    shared random yaw is applied during training only. Red dashed boxes mark the
    training losses (Eqs.~\eqref{eq:method_body_loss}
    and~\eqref{eq:method_refiner_loss}).}
    \label{fig:method_overview}
\end{figure*}

\noindent\textbf{Input and output.}
\label{sec:method_problem}%
mmGeoFuse (Fig.~\ref{fig:method_overview}) takes the point clouds of $V$
calibrated radars and outputs the person's 3D pose in world coordinates.
Each radar $v$ has a known pose:
$R_v\in\mathrm{SO}(3)$ rotates world axes into radar axes and
$c_v\in\mathbb R^3$ is the radar position, so a point $x^\ell$ in the radar's
frame lies at $x^w=R_v^{\mathsf T}x^\ell+c_v$ in the world. Each radar
processes its signal independently: range--Doppler processing keeps the
$N{=}50$ strongest moving cells, and digital
beamforming~\cite{Infineon2024DBF} estimates their angles, so a frame is a
set of points $P_{v,t}\in\mathbb R^{N\times5}$, each holding its position,
return power and radial velocity in the radar's frame. At time $t$, the input from radar $v$ is the window
$X_{v,t}=\{P_{v,t'}\}_{t'=t-4}^{t}$ of its five most recent frames. The
output is the world position $\hat Y_{t,j}\in\mathbb R^3$ of each of the
$J{=}24$ SMPL joints~\cite{loper2015smpl}. We call the pelvis ($j{=}0$) the
\emph{root}: its position $\hat r_t$ locates the person in the room, and every
other joint is an offset $\hat D_{t,j}$ from it, so
$\hat Y_{t,j}=\hat r_t+\hat D_{t,j}$ with
$\hat D_{t,0}=0$~\cite{Moon_2019_ICCV}. Locating the root is what changes most
when the person moves to a new position, and it dominates the absolute error
of single-radar baselines on held-out positions (Sec.~\ref{sec:experiments}).

\noindent\textbf{Challenges and approach.}
Two difficulties follow from this setting. (i)~Radar layouts change: the
poses are known but differ between deployments, and a network that learns how
the views relate in the room, for example from a merged world-frame point
cloud or from features fused with extrinsic embeddings, cannot generalize to the layouts other than the
training layouts. (ii)~Views fail in different ways: a radar may miss a limb
or misplace the whole person. We address (i) by predicting only in each
radar's own frame and applying the known geometry in closed form, and (ii) by
fusing the root robustly, averaging the body, and then refining bone
directions with per-view and temporal evidence. These steps correspond to
panels (a)--(c) of Fig.~\ref{fig:method_overview} and to
Secs.~\ref{sec:method_local}--\ref{sec:method_direction};
Sec.~\ref{sec:method_training} gives the training procedure.

\subsection{Per-radar local prediction}
\label{sec:method_local}

A radar's view of the person depends on their relative pose, not on where the
radar stands in the room. We therefore predict the pose in each radar's own
frame with one network shared by all radars, so the layout enters only through
the known $(R_v,c_v)$. This handles the change of coordinates but not changes
in what each radar can see, which we evaluate in Sec.~\ref{sec:experiments}.

The $5N{=}250$ points of $X_{v,t}$ are pooled into one set and encoded by a
shared Point Transformer~\cite{zhao2021point} $E_\eta$ with 24 learnable joint
tokens, giving one feature per joint, $F_{v,t}=E_\eta(X_{v,t})\in\mathbb
R^{24\times96}$. Two small heads, also shared across radars, read these
features: a local root head predicts the pelvis position $q^\ell_{v,t}$ in
the radar's frame, and a local body head reads the 23 non-root joint features and
predicts their offsets $d^\ell_{v,t,j}$ from the pelvis in the same frame.
Neither the encoder nor the heads see the extrinsics or the other radars.

We predict the root and the body separately because they behave differently
across radars. A location needs the full rigid transform to move from a
radar's frame to the world, whereas an offset needs only the rotation because
the radar position cancels. Their errors also differ: unreliable views can
produce outlying global-root hypotheses, motivating robust root fusion, whereas
pelvis-relative body offsets remove global translation and typically operate
at a human-body scale, although their predictions are not explicitly bounded.
Sec.~\ref{sec:method_fusion} therefore fuses the two differently.

\subsection{Geometric fusion}
\label{sec:method_fusion}

\noindent\textbf{Robust root fusion.}
The known pose maps each local root to a world candidate
$h_{v,t}=R_v^{\mathsf T}q^\ell_{v,t}+c_v$. A plain average lets one misplaced
candidate drag the estimate, so we minimize a radial Huber
loss~\cite{huber1964robust}:
\begin{equation}
 \hat r_t=\underset{r\in\mathbb R^3}{\operatorname{arg\,min}}
 \sum_{v=1}^{V}\rho_\tau\bigl(\|r-h_{v,t}\|_2\bigr),
 \label{eq:method_huber_root}
\end{equation}
where $\rho_\tau(s)=s^2/2$ for $s\le\tau$ and $\tau(s-\tau/2)$ otherwise.
Candidates within $\tau$ of the estimate are averaged as in least squares,
whereas a candidate farther away pulls with a constant force, so a single
wrong view cannot move the root arbitrarily far. The objective has no learned
weights and treats all radars alike, so nothing in this step is fitted to the
training layouts. We solve it by iteratively reweighted least squares and
choose $\tau$ on the validation split; for $V{=}2$ we take the midpoint.

\noindent\textbf{Body fusion by rotation and averaging.}
Rotating the local offsets into world axes makes the predictions of all radars
directly comparable, and we average them into a coarse body $D^0_t$:
\begin{equation}
 D_{v,t,j}=R_v^{\mathsf T}d^\ell_{v,t,j},\qquad
 D^0_{t,j}=\frac{1}{V}\sum_{v=1}^{V}D_{v,t,j}.
 \label{eq:method_body_fusion}
\end{equation}
Compared with merging point clouds or fusing latent features, averaging
combines complete body hypotheses that share joint semantics and a common
frame, so no learned component has to infer the layout;
Table~\ref{tab:layout_fusion} compares the three options on unseen layouts. We
keep the per-view bodies $D_{v,t}$ as evidence for refinement.

\subsection{Direction refinement}
\label{sec:method_direction}

Averaging is robust but blurs articulation: when one radar sees a limb clearly
and the others miss it, the mean pulls the limb toward the poor views, and a
single frame cannot tell such errors from real motion. We therefore keep the
fused root and the bone lengths fixed and let a refiner change only the
direction of each bone, using the views and recent poses that averaging
discards.

Each non-root joint $j$ defines a \emph{bone}, the vector from its parent
$p(j)$ in the SMPL kinematic tree to $j$; the coarse bone
$b^0_{t,j}=D^0_{t,j}-D^0_{t,p(j)}$ has length $\lambda^0_{t,j}$ and unit
direction $u^0_{t,j}$. A Transformer with one token per bone reads the current
coarse body, the six preceding coarse bodies for temporal context, and the
per-view bones from $D_{v,t}$, which show where the views agree or disagree.
It rotates each one to a new direction $\hat u_{t,j}$, at most $60^\circ$
from $u^0_{t,j}$, so that refinement corrects rather than replaces the
geometric estimate. The body is
then rebuilt outward from the root along the kinematic tree, keeping the
coarse bone lengths:
\begin{equation}
 \hat D_{t,j}=\hat D_{t,p(j)}+\lambda^0_{t,j}\,\hat u_{t,j},\qquad \hat D_{t,0}=0,
 \label{eq:method_tree_reconstruction}
\end{equation}
so a corrected parent carries its children with it. Adding the fused
root gives the final pose $\hat Y_{t,j}=\hat r_t+\hat D_{t,j}$.

\noindent\textbf{Yaw augmentation.}
The refiner works in world axes, so on its own it would learn only the body
orientations present in training. During training, with probability $0.5$ we
rotate all of its inputs and targets by one random angle about the vertical
axis, so that it sees the same motion at every orientation. Inference uses one
deterministic pass without augmentation.

\subsection{Training}
\label{sec:method_training}

We train in three stages on the training split, each with its upstream
modules frozen.
(1)~The \emph{frontend} trains the encoder and the root head together with a
cross-view fusion branch: radar-pose embeddings are attached to the joint
features, attention across views and max pooling produce one fused body, and
softmax confidence weights $\alpha_v$ combine the root candidates. It is
supervised on the full pose, the fused root, the relative body and every
candidate $h_{v,t}$. This extrinsic-conditioned branch provides supervision
to the shared frontend during training, whereas the final prediction uses local
features and the explicit geometric transforms of Sec.~\ref{sec:method_fusion}
without relying on the branch's fused outputs. Using this fused body in place
of geometric fusion gives the feature-fusion variant compared in
Table~\ref{tab:layout_fusion}.
Let $D^*_{t,j}$ denote the ground-truth root-relative body.
(2)~The \emph{local body head}, trained on the frozen features, minimizes
\begin{equation}
\resizebox{0.90\columnwidth}{!}{$\displaystyle
\mathcal L_{\mathrm{body}}
=\frac{1}{J-1}\sum_{j\ne0}
\left[
\frac{1}{V}\sum_{v=1}^{V}
\|d^\ell_{v,t,j}-R_vD^*_{t,j}\|_2
+\|D^0_{t,j}-D^*_{t,j}\|_2
\right]
$}
\label{eq:method_body_loss}
\end{equation}
The first term supervises each radar in its own frame, where $R_vD^*_{t,j}$
is the ground truth seen from radar $v$, so the head learns a purely
sensor-local task; the second supervises the fused body that is actually used.
(3)~The \emph{refiner} is trained on the frozen predictions rather than on
ground truth, so that it learns to correct the errors it will meet at test
time. For a batch of $B$ samples,
\begingroup
\setlength{\abovedisplayskip}{3pt}
\setlength{\belowdisplayskip}{3pt}
\begin{equation}
\resizebox{0.90\columnwidth}{!}{$\displaystyle
\mathcal L_{\mathrm{ref}}
=\frac{1}{|\mathcal M|}
\sum_{(b,j)\in\mathcal M}
\|\hat a_{bj}-a^*_{bj}\|_2^2
+\frac{1}{BJ}
\sum_{b,j}
\|\hat D_{bj}-D^*_{bj}\|_2
$}
\label{eq:method_refiner_loss}
\end{equation}
\endgroup
where $\hat a_{bj}$ is the predicted rotation of bone $j$ as a tangent vector
scaled by the $60^\circ$ bound, $a^*_{bj}$ is the rotation toward the
ground-truth direction clipped at that bound, and $\mathcal M$ holds the bones
valid in both skeletons. The first term supervises each correction directly;
the second measures its effect on joint positions, where errors
accumulate along the kinematic chain.

\section{Experiments}
\label{sec:experiments}

\subsection{Setup and metrics}
\label{sec:experimental_setup}

\begin{table}[t]
\centering
\begingroup
\setlength{\abovecaptionskip}{3pt}
\setlength{\belowcaptionskip}{2pt}
\caption{Single-view TI (3T4R) error increase (mm) of six-fold Position-set (Pos.) and Orientation-set (Ori.) ID over Frontal ID, where Frontal trains and tests only on frontal-facing rounds. Positive is worse; each protocol is trained independently.}
\label{table:frontal_id_delta_TI_baselines_sixfold}
\fontsize{7.5}{8.5}\selectfont
\setlength{\tabcolsep}{2pt}
\renewcommand{\arraystretch}{0.95}
\begin{tabular*}{\columnwidth}{@{\extracolsep{\fill}}lrrrr@{}}
\toprule
Model & Pos. Abs. & Pos. RR & Ori. Abs. & Ori. RR \\
\midrule
PT \cite{zhao2021point}       & +13.20 &  +6.45 & +34.32 & +42.80 \\
Wave2Body \cite{liang2026wave2body} &  +0.19 &  +6.38 & +24.24 & +45.94 \\
mmDiff \cite{fan2024mmdiff}    & +42.22 & +17.34 & +44.74 & +56.95 \\
mm-Mesh \cite{xue2021mmmesh}  & +28.04 & +21.07 & +18.25 & +31.43 \\
\midrule
Mean      & +20.91 & +12.81 & +30.39 & +44.28 \\
\bottomrule
\end{tabular*}
\endgroup
\end{table}

\begin{table*}[t]
\centering
\begingroup
\fontsize{8.5}{10}\selectfont
\setlength{\tabcolsep}{3pt}
\renewcommand{\arraystretch}{1.04}
\caption{System comparison, averaged over the six folds of each set. 22-joint absolute MPJPE (Abs.) and root-relative MPJPE (RR) in mm ($\downarrow$). ID: held-out sessions of the training conditions; OOD: the held-out position or orientation.}
\label{tab:all4_no_pc44_horizontal_mean_no_pa_root}
\begin{tabular*}{\textwidth}{@{\extracolsep{\fill}}ll*{8}{r}@{}}
\toprule
Input & Method & \multicolumn{2}{c}{Position set: ID} & \multicolumn{2}{c}{Position OOD} & \multicolumn{2}{c}{Orientation set: ID} & \multicolumn{2}{c}{Orientation OOD} \\
\cmidrule(lr){3-4}\cmidrule(lr){5-6}\cmidrule(lr){7-8}\cmidrule(lr){9-10}
 & & Abs. & RR & Abs. & RR & Abs. & RR & Abs. & RR \\
\midrule
TI (3T4R) & PT \cite{zhao2021point} & 112.51 & 64.40 & 809.19 & 164.59 & 133.63 & 100.75 & 220.69 & 199.79 \\ %
 & Wave2Body \cite{liang2026wave2body} & 114.11 & 64.96 & \underline{657.22} & 137.23 & 138.16 & 104.52 & 226.82 & 205.89 \\ %
 & mmDiff \cite{fan2024mmdiff} & 165.26 & 92.89 & 748.92 & 147.99 & 167.78 & 132.50 & \underline{211.56} & \underline{186.16} \\ %
 & mm-Mesh \cite{xue2021mmmesh} & 125.54 & 80.14 & 802.51 & 158.83 & \underline{115.75} & 90.50 & 243.11 & 226.03 \\ %
 & mmGeoFuse ($V=1$) & \underline{98.29} & \underline{54.06} & 671.05 & \underline{133.54} & 118.83 & \underline{89.58} & 219.06 & 204.50 \\ %
\midrule
Agg. (6$\times$1T3R) & PT \cite{zhao2021point} & 90.39 & 68.10 & 563.10 & 185.86 & 110.39 & 82.90 & 208.41 & 191.84 \\ %
 & Wave2Body \cite{liang2026wave2body} & 97.36 & 79.28 & \underline{353.21} & 142.50 & 130.14 & 116.14 & 203.49 & 195.48 \\ %
 & mmDiff \cite{fan2024mmdiff} & 161.59 & 99.56 & 710.35 & 138.85 & 147.55 & 126.00 & \underline{188.61} & \underline{172.61} \\ %
 & mm-Mesh \cite{xue2021mmmesh} & 95.24 & 76.96 & 719.84 & 149.73 & \textbf{\underline{83.43}} & \underline{73.16} & 236.39 & 232.59 \\ %
 & mmGeoFuse ($V=1$) & \textbf{\underline{75.14}} & \underline{55.93} & 416.41 & \underline{113.78} & 93.43 & 74.83 & 197.91 & 190.84 \\ %

\midrule
6$\times$1T3R & mmGeoFuse ($K=6$) & 76.32 & \textbf{43.36} & \textbf{81.74} & \textbf{45.43} & 91.77 & \textbf{71.91} & \textbf{110.71} & \textbf{94.54} \\ %
\bottomrule
\end{tabular*}
\par\vspace{3pt}
\begin{minipage}{\textwidth}
\fontsize{8}{9.3}\selectfont\raggedright
Bold: minimum in each column; underline: minimum within the TI or Agg.\ group. Agg.\ aggregates the six 1T3R point clouds into one input ($V{=}1$).
\end{minipage}
\endgroup
\end{table*}

\noindent\textbf{Data and inputs.}
For each of the four radar layouts in Section~\ref{sec:dataset}, we select
data from four participants and use timestamp-matched frames from the
single higher-resolution TI radar (3T4R) for comparison. To compare
fusion strategies on the same hardware, we also transform the six 1T3R
point clouds into world coordinates and merge them into one input
(Agg.). Our multi-view model retains a separate point cloud for each radar
and uses all $K{=}6$ radars unless noted.

\noindent\textbf{Generalization protocols.}
With all four layouts represented in training, we use six-fold
leave-one-position-out evaluation for the Position set and six-fold
leave-one-orientation-out evaluation for the Orientation set. Each fold trains
on five positions or orientations and tests on the sixth: the in-distribution
(ID) test uses held-out sessions of the five training conditions, and the
out-of-distribution (OOD) test uses the sixth. We average the six
folds equally within each set. For layout generalization, we train on three
layouts and test on the fourth, averaging equally over the four held-out
layouts. In this layout experiment, the additional position and orientation
OOD results use one fixed spatial split per set and are evaluated on the
three layouts seen during training.
Retained sessions are split per layout into about 80/10/10\% training,
validation and ID-test sessions (fixed seed); held-out conditions are used
only for testing.

\noindent\textbf{Implementation details.}
For the three training stages (Sec.~\ref{sec:method_training}), the frontend uses Adam with an initial learning rate of \(10^{-4}\), a batch size of 64, and cosine learning-rate decay for up to 30 epochs. The body head and refiner use AdamW with learning rates of \(10^{-3}\) and \(3\times10^{-4}\), respectively, a batch size of 256, and maximum training budgets of 100 and 300 epochs.

\noindent\textbf{Baselines and metrics.}
We train Point Transformer (PT)~\cite{zhao2021point},
Wave2Body~\cite{liang2026wave2body}, mmDiff~\cite{fan2024mmdiff},
mm-Mesh~\cite{xue2021mmmesh}, and single-input mmGeoFuse ($V{=}1$)
separately on TI and Agg. inputs. We report mean per-joint position error
on the common 22-joint SMPL skeleton~\cite{fan2026m4human,liang2026wave2body},
in millimeters. Absolute MPJPE (Abs.) measures error in world coordinates;
root-relative MPJPE (RR) subtracts the pelvis from each pose before
computing the error.

\subsection{Accuracy Across Positions and Orientations}
\label{sec:pose_positions_headings}
We first test whether spatial diversity matters, then compare six 1T3R
radars with a single 3T4R radar and separate views with an aggregated input.

\noindent\textbf{Effect of position and orientation diversity.}
Compared with a Frontal protocol that trains and tests only on the
frontal-facing rounds, four single-view TI radar baselines
show average absolute MPJPE increases of 20.91\,mm and
30.39\,mm on the six-fold Position- and Orientation-set ID tests,
respectively (Table~\ref{table:frontal_id_delta_TI_baselines_sixfold}).
This suggests that frontal-only evaluation understates the
difficulty of spatially diverse deployments, which motivates
multi-view radar sensing; it also means that errors on mmSpace
are not directly comparable to those reported on frontal-only
benchmarks.

\noindent\textbf{Distributed radars versus a single 3T4R radar.}
Six low-cost radars already carry more useful information than one
higher-resolution radar: on timestamp-matched frames, all five methods have
lower absolute MPJPE with the aggregated six-radar cloud than with the TI
radar on both ID and both OOD tests, averaged over six folds
(Table~\ref{tab:all4_no_pc44_horizontal_mean_no_pa_root}). The gain comes
mainly from localization. Root-relative error improves in only 12 of the 20
comparisons, and errors at held-out positions remain large: the best absolute
error falls only from 657.22 to 353.21\,mm (Wave2Body), and at held-out
orientations from 211.56 to 188.61\,mm (mmDiff). The wider coverage thus
helps, but merging all views into one cloud does not exploit it fully.

\noindent\textbf{Effect of retaining separate views.}
With the same six radars, switching mmGeoFuse from one aggregated cloud
to six separate views changes ID absolute MPJPE by less than 2\,mm:
from 75.14 to 76.32\,mm on the Position set and from 93.43 to 91.77\,mm
on the Orientation set. At held-out positions, absolute error falls from
416.41 to 81.74\,mm (80.4\%); at held-out orientations, it falls from
197.91 to 110.71\,mm (44.1\%). Root-relative error also falls by
60.1\% and 50.5\%, respectively. Keeping the views separate thus barely
matters in distribution but is decisive under spatial shift, which the
design in Sec.~\ref{sec:methodology} targets.

\noindent\textbf{Full system comparison.}
For each metric and test condition, we compare six-radar mmGeoFuse
with the lowest six-fold mean error among the five TI configurations.
mmGeoFuse achieves lower error in all eight comparisons. On the position
and orientation ID tests, absolute MPJPE is 22.4\% and 20.7\% lower,
respectively. At held-out positions and orientations, these reductions grow
to 87.6\% and 47.7\%, while root-relative MPJPE falls by 66.0\% and
49.2\%, respectively. These striking improvements on unseen configurations clearly demonstrate mmGeoFuse's exceptional generalization capability.

\begin{table*}[t]
\centering
\small
\setlength{\tabcolsep}{3.0pt}
\renewcommand{\arraystretch}{1.06}
\caption{Generalization and fusion design over four leave-one-layout-out folds, using observations from six radars. Errors are in mm ($\downarrow$); bold marks the lowest error in each column. ID and held-out position or orientation are evaluated on seen layouts, while unseen layout is evaluated on the held-out layout. All baseline models use the same aggregated point cloud. The lower block compares fusion strategies within our framework.}
\label{tab:layout_fusion}

\begin{tabular*}{\textwidth}{@{\extracolsep{\fill}}lrrrrrrrrrrrr@{}}
\toprule
 & \multicolumn{6}{c}{Position set}
 & \multicolumn{6}{c}{Orientation set} \\
\cmidrule(lr){2-7}\cmidrule(lr){8-13}
Method
 & \multicolumn{2}{c}{ID}
 & \multicolumn{2}{c}{Unseen pos.}
 & \multicolumn{2}{c}{Unseen layout}
 & \multicolumn{2}{c}{ID}
 & \multicolumn{2}{c}{Unseen orient.}
 & \multicolumn{2}{c}{Unseen layout} \\
\cmidrule(lr){2-3}\cmidrule(lr){4-5}
\cmidrule(lr){6-7}\cmidrule(lr){8-9}
\cmidrule(lr){10-11}\cmidrule(lr){12-13}
 & Abs. & RR & Abs. & RR & Abs. & RR
 & Abs. & RR & Abs. & RR & Abs. & RR \\
\midrule

\multicolumn{13}{@{}l}{\textit{Baselines (Point-cloud fusion)}} \\
\addlinespace[1pt]
\quad PT \cite{zhao2021point}
 & 90.31 & 68.31 & 618.92 & 170.42 & 128.89 & 69.42
 & 119.99 & 97.97 & 204.85 & 191.70 & 157.08 & 110.46 \\
\quad Wave2Body \cite{liang2026wave2body}
 & 102.49 & 85.09 & 383.78 & 138.54 & 132.89 & 79.82
 & 131.91 & 117.55 & 204.16 & 195.47 & 174.77 & 136.54 \\
\quad mmDiff \cite{fan2024mmdiff}
 & 157.15 & 101.20 & 758.65 & 138.53 & 270.45 & 99.97
 & 153.88 & 132.06 & 184.78 & 168.85 & 176.77 & 134.10 \\
\quad mm-Mesh \cite{xue2021mmmesh}
 & 106.83 & 87.85 & 752.81 & 153.93 & 134.16 & 78.93
 & \textbf{90.82} & 80.18 & 239.20 & 235.36 & 131.63 & 95.74 \\

\midrule
\multicolumn{13}{@{}l}{\textit{Fusion Ablation (Ours)}} \\
\addlinespace[1pt]
\quad Point-cloud fusion
 & 81.39 & 64.47 & 473.85 & 117.43 & 140.91 & 71.79
 & 102.44 & 88.10 & 196.06 & 190.66 & 150.11 & 106.15 \\
\quad Feature fusion
 & 89.01 & 65.97 & 105.55 & 78.36 & 208.50 & 190.10
 & 105.57 & 92.58 & 141.04 & 128.97 & 176.75 & 167.70 \\
\quad Geometric fusion
 & 91.61 & 63.86 & 96.17 & 58.27 & 109.45 & 65.10
 & 107.19 & 91.57 & 127.78 & 111.47 & 124.68 & 103.64 \\
\quad Geometric fusion + refinement
 & \textbf{78.43} & \textbf{45.73}
 & \textbf{86.73} & \textbf{46.27}
 & \textbf{102.46} & \textbf{55.89}
 & 93.44 & \textbf{73.20}
 & \textbf{119.42} & \textbf{102.29}
 & \textbf{118.10} & \textbf{94.50} \\
\bottomrule
\end{tabular*}
\end{table*}

\subsection{Layout Generalization and Ablations}
\noindent\textbf{Comparison with baseline methods.}
Table~\ref{tab:layout_fusion} compares our final model against four baselines (PT, Wave2Body, mmDiff, and mm-Mesh), all using the same aggregated point cloud from six radars.
Our method achieves the lowest absolute and root-relative (RR) errors across all OOD settings, including unseen positions, orientations, and radar layouts.
For unseen positions, it reduces absolute MPJPE from 383.78\,mm (the best baseline) to 86.73\,mm.
Under all three shifts, its absolute error stays within 1.31$\times$ its ID error, whereas every baseline's error at unseen positions is at least 3.7$\times$ its own ID error.
On unseen layouts, it achieves absolute/RR errors of 102.46/55.89\,mm and 118.10/94.50\,mm under the position and orientation splits, respectively.
It also outperforms the baselines on three of the four ID metrics, maintaining competitive in-distribution accuracy.

\noindent\textbf{Fusion ablation.}
\label{sec:Fusion_ablation}
We compare three configurations:
point-cloud fusion merges radar observations as input to our
$V{=}1$ model;
feature fusion uses the frontend body branch
(Section~\ref{sec:method_training}), replacing its confidence-based
root with the same radial Huber root used by explicit geometric fusion;
explicit geometric fusion transforms per-radar local pose predictions
into a common world coordinate system before averaging them.
Without refinement, explicit geometric fusion achieves the lowest
unseen-layout absolute and RR errors among these designs under
both protocols. Its RR errors are 65.10/103.64\,mm, compared with
71.79/106.15\,mm for point-cloud fusion and 190.10/167.70\,mm
for feature fusion. These results support explicit geometric
alignment as an important contributor to cross-layout
generalization.

Adding the refiner further reduces mean RR from 63.86/91.57 to
45.73/73.20\,mm on ID data and from 65.10/103.64 to 55.89/94.50\,mm on
unseen layouts. Since the refiner leaves the root unchanged, these gains come
entirely from articulation; they are smaller on unseen layouts (14\%/9\%)
than in distribution (28\%/20\%), so its learned cues transfer only partly
to new layouts.

\subsection{Analysis of the Number of Views}
\label{sec:view_count}
\begin{figure}[t]
  \centering
  \includegraphics[width=\columnwidth]{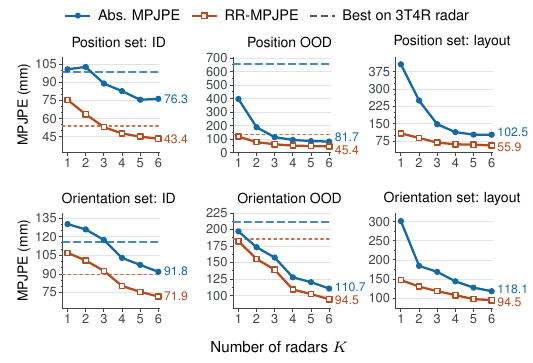}
  \caption{\textbf{Effect of the number of radars.} mmGeoFuse with the
  first $K$ radars; dashed lines mark the best of five single-3T4R models for
  each metric (unavailable for unseen layouts). ID and OOD panels average the
  six folds; layout panels average the four unseen-layout folds.}
  \label{fig:radar_number}
\end{figure}

\noindent\textbf{Where additional radar views help.}
We train a separate model for each $K\in\{1,\dots,6\}$, using the first $K$
radar IDs in the order $(1,4,2,5,3,6)$. Figure~\ref{fig:radar_number} shows that increasing $K$ from 1 to 6
reduces absolute MPJPE by 24.2\%/29.5\% on position/orientation ID,
but by 79.4\%/43.9\% on their respective OOD tests.
Unseen-layout error also falls by 74.8\%/60.9\% across the two sets, so
extra views help most when the person or layout departs from training.
RR error follows the same trend, so the gain is not just localization.

\noindent\textbf{How many compact radars match a 3T4R reference?}
Taking the best of the five single-3T4R models for each metric as the
reference, four 1T3R radars are the fewest that beat all eight absolute and
RR references on the ID and OOD tests of both sets; with three, the
Orientation-set ID errors remain higher. Beyond four radars, errors keep
falling on the Orientation set, at held-out positions and on unseen layouts,
whereas the Position-set ID absolute error levels off after five.

\subsection{Held-out participants}
Table~\ref{tab:all4_person_action_sixfold} evaluates cross-subject
generalization on unseen participants (Person OOD) using the same
six-fold models from Table~\ref{tab:all4_no_pc44_horizontal_mean_no_pa_root}. 
Across both the Position and Orientation sets, six-view mmGeoFuse
($K=6$) outperforms all single-radar TI (3T4R) models on every
metric: it lowers absolute MPJPE by 7.53 and 18.97\,mm (to 85.61
and 95.48\,mm) and root-relative MPJPE by 4.13 and 10.61\,mm
(to 52.26 and 78.52\,mm) relative to the best TI baseline in each
column.
Compared with merged six-radar inputs (Agg.), mmGeoFuse ($K=6$)
achieves the lowest error on three of the four metrics---reducing
Position absolute and root-relative MPJPE by 9.00 and 6.18\,mm
and Orientation absolute MPJPE by 2.38\,mm---and closely matches
the best merged-input model on Orientation root-relative MPJPE
(78.52 vs.\ 78.07\,mm), while outperforming single-input
mmGeoFuse ($V=1$) on all four metrics.

\begin{table}[t]
\centering
\caption{Person OOD results on the Position and Orientation sets,
averaged equally over six folds. Absolute (Abs.) and root-relative
(RR) MPJPE are in mm ($\downarrow$).}
\label{tab:all4_person_action_sixfold}
\begingroup
\fontsize{8.5}{10}\selectfont
\setlength{\tabcolsep}{2pt}
\renewcommand{\arraystretch}{1.05}

\begin{tabular*}{\columnwidth}
{@{\extracolsep{\fill}}l*{4}{r}@{}}
\toprule
& \multicolumn{2}{c}{\textbf{Position set}}
& \multicolumn{2}{c}{\textbf{Orientation set}} \\
\cmidrule(lr){2-3}\cmidrule(lr){4-5}
Method & Abs. & RR & Abs. & RR \\
\midrule

\multicolumn{5}{@{}l}{\textit{TI (3T4R)}} \\
PT \cite{zhao2021point}
& 104.76 & 63.53 & 135.71 & 103.84 \\
Wave2Body \cite{liang2026wave2body}
& 104.40 & 64.11 & 136.74 & 106.21 \\
mmDiff \cite{fan2024mmdiff}
& 149.09 & 85.78 & 156.76 & 128.21 \\
mm-Mesh \cite{xue2021mmmesh}
& 119.99 & 76.65 & 122.79 & 94.19 \\
mmGeoFuse ($V=1$)
& \underline{93.14} & \underline{56.39}
& \underline{114.45} & \underline{89.13} \\
\midrule

\multicolumn{5}{@{}l}{\textit{Agg. (6$\times$1T3R)}} \\
PT \cite{zhao2021point}
& 103.89 & 68.45 & 118.33 & 83.61 \\
Wave2Body \cite{liang2026wave2body}
& 100.86 & 73.51 & 126.68 & 110.13 \\
mmDiff \cite{fan2024mmdiff}
& 162.04 & 93.09 & 143.30 & 123.96 \\
mm-Mesh \cite{xue2021mmmesh}
& 100.03 & 72.54
& \underline{97.86} & \textbf{\underline{78.07}} \\
mmGeoFuse ($V=1$)
& \underline{94.61} & \underline{58.44}
& 100.52 & 79.63 \\
\midrule

\multicolumn{5}{@{}l}
{\textit{6$\times$1T3R (separate views)}} \\
mmGeoFuse ($K=6$)
& \textbf{85.61} & \textbf{52.26}
& \textbf{95.48} & 78.52 \\
\bottomrule
\end{tabular*}

\par\vspace{3pt}
\begin{minipage}{\columnwidth}
\fontsize{7.7}{9.2}\selectfont\raggedright
Bold marks the column minimum; underlining marks the minimum
within TI or Agg. Agg merges six radars into one input ($V=1$);
$K$ counts separate 1T3R views.
\end{minipage}
\endgroup
\end{table}

\section{Conclusion}
\label{sec:conclusion}

We presented \textbf{mmSpaceRig} a synchronized multimodal capture system, the spatially diverse \textbf{mmSpace} benchmark, and the \textbf{mmGeoFuse} 3D human pose estimation framework to address the high hardware cost and poor spatial generalization of existing radar systems. Our design builds on two core insights: greater spatial diversity severely degrades conventional radar pose estimation, whereas the spatial diversity gain of distributed low-channel radars can effectively compensate for incomplete single-view observations. Empirical results validate the design of our benchmark and demonstrate that our low-cost multi-view system substantially outperforms a higher-cost single 3T4R radar in position and orientation generalization. Moreover, we show that processing radar views independently boosts position and orientation generalization, while ablation studies confirm that explicit geometric fusion is critical for generalizing across unseen sensor layouts. Finally, we characterize the generalization gains from additional views and show that four 1T3R radars suffice to match or exceed a single 3T4R system.

\noindent\textbf{Limitations.}
Our radars are aligned only at the frame level by software timestamps, so
mmGeoFuse fuses per-radar predictions rather than raw signals; tighter
synchronization could enable signal-level fusion. We also train a separate
model for each set of radars; a single model that adapts as radars are added
or removed is left for future work.

{\fontsize{9}{10.3}\selectfont
  \bibliographystyle{ieeenat_fullname}
  \bibliography{main}

@InProceedings{zhao2021point,
  author    = {Zhao, Hengshuang and Jiang, Li and Jia, Jiaya and Torr, Philip H. S. and Koltun, Vladlen},
  title     = {{Point Transformer}},
  booktitle = {Proceedings of the IEEE/CVF International Conference on Computer Vision (ICCV)},
  pages     = {16259--16268},
  year      = {2021},
  url       = {https://openaccess.thecvf.com/content/ICCV2021/html/Zhao_Point_Transformer_ICCV_2021_paper.html}
}

@InProceedings{fan2024mmdiff,
  author    = {Fan, Junqiao and Yang, Jianfei and Xu, Yuecong and Xie, Lihua},
  title     = {Diffusion Model is a Good Pose Estimator from {3D RF-Vision}},
  booktitle = {European Conference on Computer Vision (ECCV)},
  year      = {2024},
  url       = {https://fanjunqiao.github.io/mmDiff-site/}
}

@Misc{liang2026wave2body,
  author        = {Liang, Bo and Gong, Chen and Gao, Wei and Xu, Chenren},
  title         = {{Wave2Body}: Rethinking {mmWave} Human Pose Estimation as Radar-to-Body Token Translation},
  year          = {2026},
  eprint        = {2607.18875},
  archivePrefix = {arXiv},
  primaryClass  = {cs.CV},
  note          = {arXiv:2607.18875},
  url           = {https://arxiv.org/abs/2607.18875}
}

@inproceedings{xue2021mmmesh,
  author = {Xue, Hongfei and Ju, Yan and Miao, Chenglin and Wang, Yijiang and Wang, Shiyang and Zhang, Aidong and Su, Lu},
  title = {{mmMesh}: Towards {3D} Real-Time Dynamic Human Mesh Construction Using Millimeter-Wave},
  booktitle = {Proceedings of the 19th Annual International Conference on Mobile Systems, Applications, and Services},
  series = {MobiSys '21},
  year = {2021},
  pages = {269--282},
  publisher = {Association for Computing Machinery},
  doi = {10.1145/3458864.3467679}
}

@inproceedings{yang2023mmfi,
  author = {Yang, Jianfei and Huang, He and Zhou, Yunjiao and Chen, Xinyan and Xu, Yuecong and Yuan, Shenghai and Zou, Han and Lu, Chris Xiaoxuan and Xie, Lihua},
  title = {{MM-Fi}: Multi-Modal Non-Intrusive {4D} Human Dataset for Versatile Wireless Sensing},
  booktitle = {Advances in Neural Information Processing Systems},
  volume = {36},
  year = {2023},
  url = {https://papers.nips.cc/paper_files/paper/2023/hash/3baf7a39d07e9f4f1e258a412df94521-Abstract-Datasets_and_Benchmarks.html}
}

@inproceedings{cui2023milipoint,
  author = {Cui, Han and Zhong, Shu and Wu, Jiacheng and Shen, Zichao and Dahnoun, Naim and Zhao, Yiren},
  title = {{MiliPoint}: A Point Cloud Dataset for {mmWave} Radar},
  booktitle = {Advances in Neural Information Processing Systems},
  volume = {36},
  year = {2023},
  url = {https://proceedings.neurips.cc/paper_files/paper/2023/hash/c60468eca9cd0b0083f0ff9d0aeb171a-Abstract.html}
}

@inproceedings{chen2022mmbody,
  author = {Chen, Anjun and Wang, Xiangyu and Zhu, Shaohao and Li, Yanxu and Chen, Jiming and Ye, Qi},
  title = {{mmBody} Benchmark: {3D} Body Reconstruction Dataset and Analysis for Millimeter Wave Radar},
  booktitle = {Proceedings of the 30th ACM International Conference on Multimedia},
  pages = {3501--3510},
  year = {2022},
  doi = {10.1145/3503161.3548262},
  url = {https://chen3110.github.io/mmbody/}
}

@inproceedings{rahman2024mmvr,
  author = {Rahman, Mohammad Mahbubur and Yataka, Ryoma and Kato, Sorachi and Wang, Pu and Li, Peizhao and Cardace, Adriano and Boufounos, Petros},
  title = {{MMVR}: Millimeter-wave Multi-View Radar Dataset and Benchmark for Indoor Perception},
  booktitle = {European Conference on Computer Vision},
  year = {2024},
  url = {https://www.ecva.net/papers/eccv_2024/papers_ECCV/html/10205_ECCV_2024_paper.php}
}

@inproceedings{fan2026m4human,
  author = {Fan, Junqiao and Zhou, Yunjiao and Yang, Yizhuo and Cui, Xinyuan and Zhang, Jiarui and Xie, Lihua and Yang, Jianfei and Lu, Chris Xiaoxuan and Ding, Fangqiang},
  title = {{M4Human}: A Large-Scale Multimodal {mmWave} Radar Benchmark for Human Mesh Reconstruction},
  booktitle = {Proceedings of the IEEE/CVF Conference on Computer Vision and Pattern Recognition},
  pages = {42836--42846},
  year = {2026},
  url = {https://openaccess.thecvf.com/content/CVPR2026/html/Fan_M4Human_A_Large-Scale_Multimodal_mmWave_Radar_Benchmark_for_Human_Mesh_CVPR_2026_paper.html}
}

@article{loper2015smpl,
  author    = {Loper, Matthew and Mahmood, Naureen and Romero, Javier and Pons-Moll, Gerard and Black, Michael J.},
  title     = {{SMPL}: A Skinned Multi-Person Linear Model},
  journal   = {ACM Transactions on Graphics},
  volume    = {34},
  number    = {6},
  pages     = {248:1--248:16},
  year      = {2015},
  month     = oct,
  doi       = {10.1145/2816795.2818013}
}

@article{huber1964robust,
  author    = {Huber, Peter J.},
  title     = {Robust Estimation of a Location Parameter},
  journal   = {The Annals of Mathematical Statistics},
  volume    = {35},
  number    = {1},
  pages     = {73--101},
  year      = {1964},
  month     = mar,
  doi       = {10.1214/aoms/1177703732}
}

@inproceedings{Moon_2019_ICCV,
  author    = {Moon, Gyeongsik and Chang, Ju Yong and Lee, Kyoung Mu},
  title     = {Camera Distance-Aware Top-Down Approach for {3D} Multi-Person Pose Estimation From a Single {RGB} Image},
  booktitle = {Proceedings of the IEEE/CVF International Conference on Computer Vision (ICCV)},
  year      = {2019},
  month     = oct,
  url       = {https://openaccess.thecvf.com/content_ICCV_2019/html/Moon_Camera_Distance-Aware_Top-Down_Approach_for_3D_Multi-Person_Pose_Estimation_From_ICCV_2019_paper.html}
}

@techreport{Infineon2024DBF,
  author      = {{Infineon Technologies AG}},
  title       = {Digital Beamforming using {DEMO BGT60TR13C}: For Range and Angle Estimation},
  institution = {Infineon Technologies AG},
  number      = {AN155322},
  note        = {Revision 1.40},
  year        = {2024},
  month       = jan,
  url         = {https://www.infineon.com/assets/row/public/documents/30/42/infineon-an155322-digital-beamforming-using-the-demo-bgt60tr13c-radar-sensor-applicationnotes-en.pdf}
}

@article{engel2025mmradpose,
  author = {Engel, Lukas and Mueller, Jonas and Feria Rendon, Eduardo Javier and Dorschky, Eva and Krauss, Daniel and Ullmann, Ingrid and Eskofier, Bjoern M. and Vossiek, Martin},
  title = {Advanced Millimeter Wave Radar-Based Human Pose Estimation Enabled by a Deep Learning Neural Network Trained With Optical Motion Capture Ground Truth Data},
  journal = {IEEE Journal of Microwaves},
  volume = {5},
  number = {2},
  year = {2025},
  doi = {10.1109/JMW.2025.3535525},
  url = {https://doi.org/10.1109/JMW.2025.3535525}
}

@misc{jia2026perceptalign,
 author={Jia, Songming and Lu, Yan and Liu, Bin and Zhang, Xiang and Zhao, Peng and Tang, Xinmeng and Wei, Yelin and Huang, Jinyang and Yan, Huan and Liu, Zhi},
 title={Breaking Coordinate Overfitting: Geometry-Aware {WiFi} Sensing for Cross-Layout {3D} Pose Estimation},
 year={2026},eprint={2601.12252},archivePrefix={arXiv},primaryClass={cs.HC},
 note={arXiv:2601.12252},
 url={https://arxiv.org/abs/2601.12252}
}

@inproceedings{jiang2020wipose,
 author={Jiang, Wenjun and Xue, Hongfei and Miao, Chenglin and Wang, Shiyang and Lin, Sen and Tian, Chong and Murali, Srinivasan and Hu, Haochen and Sun, Zhi and Su, Lu},
 title={Towards {3D} Human Pose Construction Using {WiFi}},
 booktitle={Proceedings of the 26th Annual International Conference on Mobile Computing and Networking},
 year={2020},pages={295--308},
 doi={10.1145/3372224.3380900},
 url={https://engineering.purdue.edu/~lusu/papers/MobiCom2020.pdf}
}

@inproceedings{kato2026rhamp,
  author = {Kato, Sorachi and Wang, Pu and Fujihashi, Takuya and Markham, Andrew},
  title = {Heatmap-to-{SMPL} Multi-View Radar Transformer for Multi-Person {3D} Pose Estimation},
  booktitle = {IEEE International Conference on Acoustics, Speech, and Signal Processing},
  year = {2026},
  doi = {10.1109/ICASSP55912.2026.11463668},
  url = {https://www.merl.com/publications/TR2026-040}
}

@inproceedings{kini2024transhupr,
  author = {Kini, Niraj Prakash and Shiue, Ruey-Horng and Chandra, Ryan and Peng, Wen-Hsiao and Ma, Ching-Wen and Hwang, Jenq-Neng},
  title = {{TransHuPR}: Cross-View Fusion Transformer for Human Pose Estimation Using {mmWave} Radar},
  booktitle = {35th British Machine Vision Conference},
  publisher = {BMVA},
  year = {2024},
  url = {https://bmvc2024.org/proceedings/686/}
}

@inproceedings{kini2026millimamba,
  author = {Kini, Niraj Prakash and Tsai, Shiau-Rung and Lin, Guan-Hsun and Peng, Wen-Hsiao and Ma, Ching-Wen and Hwang, Jenq-Neng},
  title = {{milliMamba}: Specular-Aware Human Pose Estimation via Dual {mmWave} Radar with Multi-Frame Mamba Fusion},
  booktitle = {Proceedings of the IEEE/CVF Winter Conference on Applications of Computer Vision},
  year = {2026},
  doi = {10.1109/WACV61042.2026.00150}
}

@inproceedings{lee2023hupr,
  author = {Lee, Shih-Po and Kini, Niraj Prakash and Peng, Wen-Hsiao and Ma, Ching-Wen and Hwang, Jenq-Neng},
  title = {{HuPR}: A Benchmark for Human Pose Estimation Using Millimeter Wave Radar},
  booktitle = {Proceedings of the IEEE/CVF Winter Conference on Applications of Computer Vision},
  pages = {5715--5724},
  year = {2023},
  url = {https://openaccess.thecvf.com/content/WACV2023/html/Lee_HuPR_A_Benchmark_for_Human_Pose_Estimation_Using_Millimeter_Wave_WACV_2023_paper.html}
}

@article{shi2022mpose,
  author = {Shi, Cong and Lu, Li and Liu, Jian and Wang, Yan and Chen, Yingying and Yu, Jiadi},
  title = {{mPose}: Environment- and Subject-Agnostic {3D} Skeleton Posture Reconstruction Leveraging a Single {mmWave} Device},
  journal = {Smart Health},
  volume = {23},
  pages = {100228},
  year = {2022},
  doi = {10.1016/j.smhl.2021.100228}
}

@article{wu2023rfmask,
  author = {Wu, Zhi and Zhang, Dongheng and Xie, Chunyang and Yu, Cong and Chen, Jinbo and Hu, Yang and Chen, Yan},
  title = {{RFMask}: A Simple Baseline for Human Silhouette Segmentation With Radio Signals},
  journal = {IEEE Transactions on Multimedia},
  volume = {25},
  pages = {4730--4741},
  year = {2023},
  doi = {10.1109/TMM.2022.3181455},
  url = {https://doi.org/10.1109/TMM.2022.3181455}
}

@inproceedings{xue2023mmgpe,
  author = {Xue, Hongfei and Cao, Qiming and Miao, Chenglin and Ju, Yan and Hu, Haochen and Zhang, Aidong and Su, Lu},
  title = {Towards Generalized {mmWave}-based Human Pose Estimation through Signal Augmentation},
  booktitle = {Proceedings of the 29th Annual International Conference on Mobile Computing and Networking},
  series = {MobiCom '23},
  year = {2023},
  doi = {10.1145/3570361.3613302}
}

@inproceedings{yan2024personinwifi3d,
 author={Yan, Kangwei and Wang, Fei and Qian, Bo and Ding, Han and Han, Jinsong and Wei, Xing},
 title={{Person-in-WiFi 3D}: End-to-End Multi-Person {3D} Pose Estimation with {Wi-Fi}},
 booktitle={Proceedings of the IEEE/CVF Conference on Computer Vision and Pattern Recognition},
 year={2024},pages={969--978},
 url={https://openaccess.thecvf.com/content/CVPR2024/html/Yan_Person-in-WiFi_3D_End-to-End_Multi-Person_3D_Pose_Estimation_with_Wi-Fi_CVPR_2024_paper.html}
}

@article{adib2015rfcapture,
author = {Fadel Adib and Chen-Yu Hsu and Hongzi Mao and Dina Katabi and Fr{\'e}do Durand},
title = {Capturing the Human Figure Through a Wall},
journal = {ACM Transactions on Graphics},
volume = 34,
number = 6,
pages = {1--13},
year = 2015
}

@article{an2021mars,
author = {Sizhe An and Umit Y. Ogras},
title = {{MARS}: {mmWave}-based Assistive Rehabilitation System for Smart Healthcare},
journal = {ACM Transactions on Embedded Computing Systems},
volume = 20,
number = {5s},
pages = {1--22},
year = 2021
}

@inproceedings{an2022mri,
author = {Sizhe An and Yin Li and Umit Ogras},
title = {{mRI}: Multi-modal {3D} Human Pose Estimation Dataset using {mmWave}, {RGB-D}, and Inertial Sensors},
booktitle = {Advances in Neural Information Processing Systems (NeurIPS), Datasets and Benchmarks Track},
volume = 35,
pages = {27414--27426},
year = 2022
}

@article{canil2024oracle,
author = {Marco Canil and Jacopo Pegoraro and Anish Shastri and Paolo Casari and Michele Rossi},
title = {{ORACLE}: Occlusion-Resilient and Self-Calibrating {mmWave} Radar Network for People Tracking},
journal = {IEEE Sensors Journal},
volume = 24,
number = 3,
pages = {3157--3171},
year = 2024
}

@inproceedings{choi2025mvdopplerpose,
author = {Jaeho Choi and Soheil Hor and Shubo Yang and Amin Arbabian},
title = {{MVDoppler-Pose}: Multi-Modal Multi-View {mmWave} Sensing for Long-Distance Self-Occluded Human Walking Pose Estimation},
booktitle = {Proceedings of the IEEE/CVF Conference on Computer Vision and Pattern Recognition (CVPR)},
pages = {27750--27759},
year = 2025
}

@inproceedings{duan2025argus,
author = {Di Duan and Shengzhe Lyu and Mu Yuan and Hongfei Xue and Tianxing Li and Weitao Xu and Kaishun Wu and Guoliang Xing},
title = {Argus: Multi-View Egocentric Human Mesh Reconstruction Based on Stripped-Down Wearable {mmWave} Add-on},
booktitle = {Proceedings of the ACM Conference on Embedded Networked Sensor Systems (SenSys)},
pages = {1--14},
year = 2025
}

@inproceedings{guendel2021continuous,
author = {Ronny Gerhard Guendel and Matteo Unterhorst and Ennio Gambi and Francesco Fioranelli and Alexander Yarovoy},
title = {Continuous Human Activity Recognition for Arbitrary Directions with Distributed Radars},
booktitle = {Proceedings of the IEEE Radar Conference (RadarConf)},
pages = {1--6},
year = 2021
}

@inproceedings{ho2024rtpose,
author = {Yuan-Hao Ho and Jen-Hao Cheng and Sheng Yao Kuan and Zhongyu Jiang and Wenhao Chai and Hsiang-Wei Huang and Chih-Lung Lin and Jenq-Neng Hwang},
title = {{RT-Pose}: A {4D} Radar Tensor-Based {3D} Human Pose Estimation and Localization Benchmark},
booktitle = {Proceedings of the European Conference on Computer Vision (ECCV)},
pages = {107--125},
year = 2024
}

@inproceedings{hor2023mvdoppler,
author = {Soheil Hor and Shubo Yang and Jaeho Choi and Amin Arbabian},
title = {{MVDoppler}: Unleashing the Power of Multi-View {Doppler} for MicroMotion-based Gait Classification},
booktitle = {Advances in Neural Information Processing Systems (NeurIPS), Datasets and Benchmarks Track},
volume = 36,
pages = {58064--58074},
year = 2023
}

@inproceedings{iskakov2019learnable,
author = {Karim Iskakov and Egor Burkov and Victor Lempitsky and Yury Malkov},
title = {Learnable Triangulation of Human Pose},
booktitle = {Proceedings of the IEEE/CVF International Conference on Computer Vision (ICCV)},
pages = {7717--7726},
year = 2019
}

@inproceedings{kato2025raptr,
author = {Sorachi Kato and Ryoma Yataka and Pu Wang and Pedro Miraldo and Takuya Fujihashi and Petros Boufounos},
title = {{RAPTR}: Radar-based {3D} Pose Estimation using Transformer},
booktitle = {Advances in Neural Information Processing Systems (NeurIPS)},
volume = 38,
pages = {190749--190768},
year = 2025
}

@article{li2021sequential,
author = {Haobo Li and Ajay Mehul and Julien Le Kernec and Sevgi Z. Gurbuz and Francesco Fioranelli},
title = {Sequential Human Gait Classification With Distributed Radar Sensor Fusion},
journal = {IEEE Sensors Journal},
volume = 21,
number = 6,
pages = {7590--7603},
year = 2021
}

@inproceedings{li2023mmego,
author = {Wenwei Li and Ruofeng Liu and Shuai Wang and Dongjiang Cao and Wenchao Jiang},
title = {Egocentric Human Pose Estimation using Head-mounted {mmWave} Radar},
booktitle = {Proceedings of the ACM Conference on Embedded Networked Sensor Systems (SenSys)},
pages = {431--444},
year = 2023
}

@inproceedings{li2025medusa,
author = {Yilong Li and Ramanujan K. Sheshadri and Karthik Sundaresan and Eugene Chai and Yijing Zeng and Jayaram Raghuram and Suman Banerjee},
title = {Medusa: Scalable Multi-View Biometric Sensing in the Wild with Distributed {MIMO} Radars},
booktitle = {Proceedings of the ACM International Conference on Mobile Computing and Networking (MobiCom)},
pages = {78--92},
year = 2025
}

@inproceedings{qiu2019crossview,
author = {Haibo Qiu and Chunyu Wang and Jingdong Wang and Naiyan Wang and Wenjun Zeng},
title = {Cross View Fusion for {3D} Human Pose Estimation},
booktitle = {Proceedings of the IEEE/CVF International Conference on Computer Vision (ICCV)},
pages = {4341--4350},
year = 2019
}

@article{sengupta2020mmpose,
author = {Arindam Sengupta and Feng Jin and Renyuan Zhang and Siyang Cao},
title = {mm-Pose: Real-Time Human Skeletal Posture Estimation Using {mmWave} Radars and {CNNs}},
journal = {IEEE Sensors Journal},
volume = 20,
number = 17,
pages = {10032--10044},
year = 2020
}

@inproceedings{sun2026muldar,
author = {Xinghua Sun and Qiancheng Li and Akshay Gadre},
title = {{MulDar}: Unleashing the Potential of Distributed {COTS} {mmWave} Radar by Exploiting Cross-Device Channels},
booktitle = {Proceedings of the ACM International Conference on Mobile Systems, Applications, and Services (MobiSys)},
pages = {309--323},
year = 2026
}

@techreport{ti_cascade_imaging,
author = {{Texas Instruments}},
title = {Imaging Radar Using Cascaded {mmWave} Sensor Reference Design},
institution = {Texas Instruments},
type = {Design Guide},
number = {TIDUEN5A (TIDEP-01012)},
year = 2020,
note = {\url{https://www.ti.com/lit/ug/tiduen5a/tiduen5a.pdf}}
}

@inproceedings{tu2020voxelpose,
author = {Hanyue Tu and Chunyu Wang and Wenjun Zeng},
title = {{VoxelPose}: Towards Multi-Camera {3D} Human Pose Estimation in Wild Environment},
booktitle = {Proceedings of the European Conference on Computer Vision (ECCV)},
pages = {197--212},
year = 2020
}

@misc{wang2020displaced,
author = {Guohua Wang and Kumar Vijay Mishra},
title = {Displaced Sensor Automotive Radar Imaging},
howpublished = {arXiv:2010.04085},
year = 2020
}

@article{xie2024rpm2,
author = {Chunyang Xie and Dongheng Zhang and Zhi Wu and Cong Yu and Yang Hu and Yan Chen},
title = {{RPM 2.0}: {RF}-Based Pose Machines for Multi-Person {3D} Pose Estimation},
journal = {IEEE Transactions on Circuits and Systems for Video Technology},
volume = 34,
number = 1,
pages = {490--503},
year = 2024
}

@inproceedings{yuan2025octonet,
author = {Dongsheng Yuan and Xie Zhang and Weiying Hou and Sheng Lyu and Yuemin Yu and Luca Jiang-Tao Yu and Chengxiao Li and Chenshu Wu},
title = {{OctoNet}: A Large-Scale Multi-Modal Dataset for Human Activity Understanding Grounded in Motion-Captured {3D} Pose Labels},
booktitle = {Advances in Neural Information Processing Systems (NeurIPS), Datasets and Benchmarks Track},
volume = 38,
pages = {15609--15633},
year = 2025
}

@inproceedings{zhang2024super,
author = {Bo Zhang and Zimeng Zhou and Boyu Jiang and Rong Zheng},
title = {{SUPER}: Seated Upper Body Pose Estimation using {mmWave} Radars},
booktitle = {Proceedings of the IEEE/ACM International Conference on Internet-of-Things Design and Implementation (IoTDI)},
pages = {181--191},
year = 2024
}

@inproceedings{zhao2018rfpose,
author = {Mingmin Zhao and Tianhong Li and Mohammad Abu Alsheikh and Yonglong Tian and Hang Zhao and Antonio Torralba and Dina Katabi},
title = {Through-Wall Human Pose Estimation Using Radio Signals},
booktitle = {Proceedings of the IEEE Conference on Computer Vision and Pattern Recognition (CVPR)},
pages = {7356--7365},
year = 2018
}

@inproceedings{zhao2018rfpose3d,
author = {Mingmin Zhao and Yonglong Tian and Hang Zhao and Mohammad Abu Alsheikh and Tianhong Li and Rumen Hristov and Zachary Kabelac and Dina Katabi and Antonio Torralba},
title = {{RF}-Based {3D} Skeletons},
booktitle = {Proceedings of the ACM Special Interest Group on Data Communication (SIGCOMM)},
pages = {267--281},
year = 2018
}

@misc{zuo2025rfbehavior,
author = {Si Zuo and Yuqing Song and Jin Han and Sahar Golipoor and Ying Liu and Xujun Ma and Petter Holme and Stephan Sigg},
title = {{RF-Behavior}: A Multimodal Radio-Frequency Dataset for Activity and Affective Behavior Analysis},
howpublished = {arXiv:2511.06020},
year = 2025
}

@article{wang2026rfhoi,
  author = {Wang, Lihao and Gao, Linlu and Yu, Jiacan and Lin, Yanyu and Yin, Yifan and Wang, Jianxin and Shu, Tianmin and Zhao, Renjie},
  title = {{RF-HOI}: Recognize Human-Object Interaction with Radio Frequency Signals},
  journal = {Proceedings of the ACM on Interactive, Mobile, Wearable and Ubiquitous Technologies},
  volume = {10},
  number = {3},
  pages = {1--36},
  year = {2026},
  doi = {10.1145/3831638}
}

@misc{google2021nesthub,
author = {{Google Research}},
title = {Contactless Sleep Sensing in {Nest Hub}},
howpublished = {\url{https://research.google/blog/contactless-sleep-sensing-in-nest-hub/}},
year = 2021,
note = {Accessed: Oct.~29, 2026}
}

@misc{amazon2022halorise,
author = {{Amazon Science}},
title = {{Amazon Halo Rise} Advances the Future of Sleep},
howpublished = {\url{https://www.amazon.science/blog/amazon-halo-rise-advances-the-future-of-sleep}},
year = 2022,
note = {Accessed: Oct.~29, 2026}
}

@misc{aqara2023fp2,
author = {{Aqara}},
title = {Presence Sensor {FP2}},
howpublished = {\url{https://www.aqara.com/en/product/presence-sensor-fp2/}},
year = 2023,
note = {Accessed: Oct.~29, 2026}
}

@misc{guo2026dghmesh,
  author = {Guo, Rongxiao and Chen, Qingchao},
  title = {{DGHMesh}: A Large-scale Dual-radar {mmWave} Dataset and Generalization-focused Benchmark for Human Mesh Reconstruction},
  year = {2026},
  eprint = {2604.22827},
  archivePrefix = {arXiv},
  note = {arXiv:2604.22827},
  url = {https://arxiv.org/abs/2604.22827}
}

@article{uhlrich2023opencap,
  author  = {Uhlrich, Scott D. and Falisse, Antoine and Kidzi{\'n}ski, {\L}ukasz and Muccini, Julie and Ko, Michael and Chaudhari, Akshay S. and Hicks, Jennifer L. and Delp, Scott L.},
  title   = {{OpenCap}: Human Movement Dynamics from Smartphone Videos},
  journal = {PLOS Computational Biology},
  volume  = {19},
  number  = {10},
  pages   = {e1011462},
  year    = {2023},
  doi     = {10.1371/journal.pcbi.1011462}
}

@article{liu2026densepose,
  author  = {Liu, Jiang and Huang, Yan and Zhang, Yanjun and Tian, Chengchang and Yang, Zhen and Zheng, Kaihang and Zhou, Rui and Zhang, Hui and Chen, Jixin and Hong, Wei},
  title   = {Human Pose Estimation Using Millimeter-Wave Radar: Prototype, Dataset, and Method},
  journal = {Engineering},
  year    = {2026},
  doi     = {10.1016/j.eng.2026.10.001}
}

@manual{infineon2025cy8ckit,
  author       = {{Infineon Technologies AG}},
  title        = {Getting Started with {CY8CKIT-062S2-AI}: {PSOC} 6 {AI} Evaluation Kit},
  year         = {2025},
  note         = {User guide 002-40023, Rev. *B, December 15},
  url          = {https://www.infineon.com/assets/row/public/documents/30/68/infineon-cy8ckit-062s2-ai-getting-started-gettingstarted-en.pdf}
}

@manual{infineon2023bgt60tr13c,
  author       = {{Infineon Technologies AG}},
  title        = {{BGT60TR13C} Datasheet},
  year         = {2023},
  note         = {Version 2.4.9, November 21},
  url          = {https://www.infineon.com/assets/row/public/documents/24/49/infineon-bgt60tr13c-datasheet-en.pdf}
}

@article{su2025high,
  title={A high-fidelity mmwave radar dataset for privacy-sensitive human pose estimation},
  author={Su, Yuanzhi and Hou, Huiying and Lan, Haifeng and Ma, Christina Zong-Hao},
  journal={Bioengineering},
  volume={12},
  number={8},
  pages={891},
  year={2025},
  publisher={MDPI}
}

@Misc{easymocap,
    title = {EasyMoCap - Make human motion capture easier.},
    howpublished = {Github},
    year = {2021},
    key = {EasyMoCap},
    url = {https://github.com/zju3dv/EasyMocap}
}

@inproceedings{shuai2022multinb,
  title={Novel View Synthesis of Human Interactions from Sparse
Multi-view Videos},
  author={Shuai, Qing and Geng, Chen and Fang, Qi and Peng, Sida and Shen, Wenhao and Zhou, Xiaowei and Bao, Hujun},
  booktitle={SIGGRAPH Conference Proceedings},
  year={2022}
}

@article{zhang2000flexible,
  title={A flexible new technique for camera calibration},
  author={Zhang, Zhengyou},
  journal={IEEE Transactions on pattern analysis and machine intelligence},
  volume={22},
  number={11},
  pages={1330--1334},
  year={2000},
  publisher={Ieee}
}
}
\end{document}